\documentclass[letterpaper]{article} 
\usepackage{aaai2027}  
\usepackage[hyphens]{url}  
\usepackage{graphicx} 
\usepackage{natbib}  
\usepackage{caption} 
\usepackage{algorithm}
\usepackage{algorithmic}

\usepackage{amsmath}
\usepackage{amsfonts}
\usepackage{amssymb}
\usepackage{subcaption}
\usepackage{amsthm}

\newtheorem{theorem}{Theorem}
\newtheorem{proposition}[theorem]{Proposition}

\usepackage{newfloat}
\usepackage{listings}
\DeclareCaptionStyle{ruled}{labelfont=normalfont,labelsep=colon,strut=off} 
\floatstyle{ruled}
\newfloat{listing}{tb}{lst}{}
\floatname{listing}{Listing}

\usepackage{booktabs}

\nocopyright 

\title{REACH: Trust-Weighted Sensor Fusion through Reachability Estimation for Robust Robot Policy Learning}
\author {
    Prajwal Koirala, Mark Campbell
}
\affiliations {
    Cornell University \\
    Ithaca, New York, USA \\
    \{pk596, mc288\} @cornell.edu
}

\begin{document}

\maketitle

\begin{abstract}
Learning robot policies from offline datasets increasingly relies on multimodal observations such as multiple RGB cameras and depth sensors. While multimodal sensing has the potential to improve robustness, existing fusion mechanisms often become overly dependent on particular modalities or structurally privileged components, leading to brittle behavior when sensors become unavailable or corrupted at deployment. We present \emph{REACH}, a representation-learning framework for multimodal offline robot learning that estimates sensor trust through goal-conditioned reachability. REACH learns modality-specific latent representations using reachability and dynamics objectives, and performs deployment-time fusion by weighting each candidate latent according to its estimated dynamic consistency with previously observed trajectories. 
Experiments on multimodal robotic manipulation tasks demonstrate that REACH matches or exceeds baselines under nominal sensing conditions while providing substantially improved robustness to missing and corrupted sensor observations. 
To facilitate future research, we also release a benchmark and baseline implementations for evaluating multimodal sensor fusion in offline robot learning.
\end{abstract}

\begin{links}
    \link{Code}{https://github.com/PrajwalKoirala/reach.git}
\end{links}

\section{Introduction}

Learning robot policies from large, pre-collected datasets has emerged as a practical alternative to online interaction, enabling both offline reinforcement learning (RL) and behavior cloning (BC) to acquire complex behaviors without costly or unsafe exploration \cite{levine2020offline, chi2023diffusion}. In many robotic learning settings, these datasets contain multimodal observations collected from heterogeneous sensors, including multiple RGB cameras, depth sensors, and proprioceptive measurements. Such sensor diversity often offers inherent redundancy: different modalities capture complementary aspects of the environment and exhibit distinct failure modes, suggesting that policies should degrade gracefully when individual sensors become corrupted or unavailable. In practice, however, this robustness is rarely realized. End-to-end multimodal policies frequently exhibit modality imbalance, relying disproportionately on a subset of highly predictive sensors while underutilizing other modalities. Consequently, corruption or removal of a seemingly redundant sensor can cause severe performance degradation despite the presence of alternative observations \cite{reichlin2026geometry}. Similar optimization biases have been widely observed in multimodal representation learning, where gradient dynamics encourage information flow through dominant modalities at the expense of complementary ones \cite{ peng2022balanced, huang2022modality}.

\begin{figure}[t]
    \centering
    \includegraphics[width=1\linewidth]{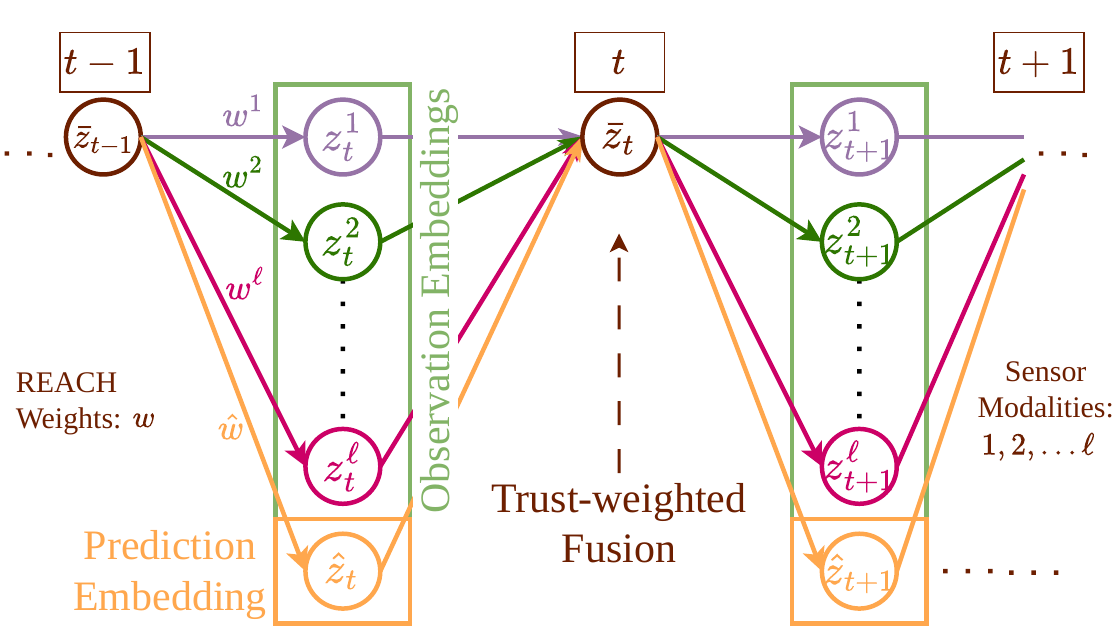}
    \caption{Trust-weighted fusion in REACH. Given the previous fused state $\bar{z}_{t-1}$, each candidate latent (measurement and prediction) receives a trust weight $w$ computed using the reachability function. The fused/updated latent $\bar{z}_{t}$ is the normalized weighted average of all candidates.}
    \label{fig:reach_intro}
\end{figure}

Recent work addresses this challenge through structured multimodal representations and adaptive fusion mechanisms. Contrastive and cross-modal objectives improve alignment across sensing modalities, while attention-based fusion learns observation-dependent feature weighting \cite{becker2023combining, liu2023alpha}. More recently, methods such as MetricMM incorporate temporal consistency and uncertainty-aware fusion via learned latent predictions \cite{reichlin2026geometry}. Although these methods improve representation quality, they largely treat sensor reliability as a function of latent similarity, learned attention weights, or prediction consistency. As a result, the inference process remains anchored to components whose reliability is itself learned from nominal training distributions. Under deployment-time sensor corruption or distribution shift, these reference representations, attention scores, or predictive models may become unreliable, causing fusion errors to propagate across modalities. More fundamentally, existing approaches rarely assess whether an observation is dynamically consistent with the behaviors represented in the dataset, limiting their ability to distinguish trustworthy sensor information from corrupted observations \cite{yang2024towards, zhang2022corruption}.

The central insight of this work is to formulate sensor trustworthiness in terms of reachability rather than representation similarity \cite{bansal2017hamilton}. Instead of asking whether two latent representations are close in feature space, we ask whether an observation is dynamically consistent with the trajectories represented in the offline dataset. Sensor corruption often produces latent states that appear plausible in isolation yet are inconsistent with the underlying dynamics of the demonstrated behaviors, making them unlikely to be reachable from previously observed states under the behavior policy. Reachability therefore provides a principled estimate of sensor reliability without assuming any modality or learned component is inherently trustworthy. We instantiate this idea in REACH (Reachability Estimate for Asymmetric Cross-modal Heuristics), a multimodal representation learning and post-hoc fusion framework for offline RL and BC. REACH jointly learns modality-specific representations and a goal-conditioned reachability model that estimates transition likelihoods in latent space. At inference, the reachability
score between the previously fused latent state and each modality-specific observation
serves as a trust weight (Figure~\ref{fig:reach_intro}), automatically downweighting
dynamically inconsistent modalities while treating learned dynamics as additional
evidence rather than a privileged reference.


Beyond fusion, we identify a broader evaluation gap: existing benchmarks such as D4RL \cite{fu2020d4rl} and OGBench \cite{park2025ogbench} evaluate policies under nominal sensing but provide limited insight into robustness against deployment-time sensor corruption. To address this, we introduce a benchmark suite for multimodal offline robot learning with manipulation tasks, controlled corruption protocols, and standardized baselines. In summary, this paper makes three main contributions: 

\begin{itemize} 
\item REACH, a representation-learning and fusion framework that estimates deployment-time sensor trust via goal-conditioned reachability, without relying on a privileged reference modality. 
\item A benchmark suite for multimodal offline robot learning, with controlled sensor corruption protocols and standardized baselines. 
\item Results demonstrating the robustness of a single pretrained REACH representation across a range of sensor configurations and corruption protocols, together with a conditional bound on the influence of corrupted observations during fusion.
\end{itemize}

\section{Preliminaries}
\label{sec:preliminaries}

\paragraph{Multimodal partially observable MDP.}
We consider a partially observable Markov decision process (POMDP) $(\mathcal{S}, \mathcal{A}, \mathcal{O}^{1:N}, T, r, \gamma)$, where $N$ heterogeneous sensors observe a shared latent state. At time
$t$, the latent state $s_t\in\mathcal{S}$ generates multimodal observations
$o_t^{1:N}=(o_t^1,\ldots,o_t^N)$ according to
$o_t^\ell\sim p_\ell(\cdot\mid s_t)$ for each modality $\ell$. An action $a_t \in \mathcal{A}$ induces the transition $s_{t+1} \sim T(\cdot \mid s_t,a_t)$ and reward $r_t = r(s_t,a_t)$. Since the latent state is unobserved, policies operate on multimodal observations and are evaluated by the expected discounted return
$\mathbb{E}_{\pi}\!\left[\sum_{t=0}^{\infty}\gamma^t r_t\right],$
where $\gamma \in [0,1)$ is the discount factor.

Each modality is independently encoded into a shared latent space by
$E_\ell:\mathcal{O}^\ell\rightarrow\mathcal{Z}$, yielding
$z_t^\ell=E_\ell(o_t^\ell)$. A fusion module then aggregates
$\{z_t^\ell\}_{\ell=1}^{N}$ into a fused latent representation
$\bar{z}_t$, which serves as the policy input.

\paragraph{Offline policy learning.}
We assume access to a fixed offline dataset
$\mathcal{D}=\{(o_t^{1:N},a_t,r_t,o_{t+1}^{1:N})\}$,
collected by an unknown behavior policy $\pi_\beta$, with no additional environment interaction. In offline reinforcement learning, the objective is to maximize the expected return while remaining close to the support of the dataset, since actions outside the behavior distribution cannot be reliably evaluated. This principle is commonly expressed as
\begin{equation}
\label{eq:kl_constraint}
\max_{\pi}\;
\mathbb{E}_{\pi}\!\left[\sum_{t\ge0}\gamma^tr_t\right]
\quad
\text{s.t.}
\quad
D_{\mathrm{KL}}\!\bigl(\pi(\cdot|o)\,\|\,\pi_\beta(\cdot|o)\bigr)\le\varepsilon,
\end{equation}
which is enforced either explicitly or implicitly by many offline RL algorithms \cite{peng2019advantage,fujimoto2021minimalist, kumar2020conservative}. In the limiting case where the policy is constrained to remain as close as possible to the behavior distribution, the offline RL objective reduces to supervised imitation:
\[
\mathcal{L}_{\mathrm{BC}}
= - \mathbb{E}_{(o,a)\sim\mathcal{D}}
\left[
\log\pi_\theta(a|o)
\right].
\]

Throughout this work, REACH learns modality representations independently of the downstream policy optimization. We evaluate these frozen representations using both behavior cloning and Implicit Q-Learning (IQL)\cite{kostrikov2021offline}, a value-regularized offline RL algorithm that uses Advantage-weighted Regression (AWR) \cite{peng2019advantage} for policy extraction.

\paragraph{Goal-conditioned reachability.}
Beyond geometric similarity, we are interested in whether a latent state is \emph{dynamically reachable} from another under the behavior represented in the offline dataset \cite{chane2021goal, park2025ogbench}. Let a policy $\pi$ induce a trajectory of latent states $z_0, z_1, \ldots$, where $z_t = E(o_t)$. The goal-conditioned reachability function is defined as
\begin{equation}
\label{eq:reachability_def}
\begin{aligned}
V^{\pi}(z,z')
&=
\mathbb{E}_{\pi}\!\left[
\gamma^{\tau(z')}
\,\middle|\, z_0=z \right], \\
\tau(z') &= \inf\{t\ge0 : z_t=z'\},
\end{aligned}
\end{equation}
with the convention $\gamma^\infty\!=\!0$ if $z'$ is never reached. Intuitively, $V^\pi(z,z')$ measures how readily a trajectory beginning at $z$ reaches the target latent $z'$, assigning higher values to states that are reached quickly under the policy. 
During training, a modality-specific latent and the fused latent from the same synchronized observation provide a known example of this correspondence, even when their numerical values differ.
Unlike conventional distance metrics, reachability is intrinsically asymmetric, reflecting the directional nature of transitions induced by environment dynamics and the behavior policy. Throughout this work we consider reachability under the offline behavior policy $\pi_\beta$ and omit the superscript when unambiguous, writing $V(z,z')$. Reachability formulations of this form have previously appeared in control-theoretic safety analysis \cite{bansal2017hamilton, ganai2023iterative}.

\section{Methodology}
\label{sec:methodology}
This section introduces REACH, whose key component is a learned asymmetric reachability function over the latent space. We first define this reachability function and establish its Bellman fixed-point characterization. We then introduce three complementary representation-learning objectives that shape the learned modality-specific representations. Finally, we show how the learned reachability function enables multimodal fusion during training and motivates the inference-time fusion procedure presented subsequently.

\subsection{Learning Goal-Conditioned Reachability}
\label{sec:reachability}
The reachability function introduced in Eq.~\ref{eq:reachability_def} in Section~\ref{sec:preliminaries} satisfies a Bellman recursion under the behavior policy. Specifically, letting $P_\beta(\cdot\mid z)$ denote the one-step latent transition kernel induced by the offline dataset, the reachability function is characterized as the unique fixed point of the operator Bellman operator $\mathcal{T}$,
\begin{equation}
\label{eq:bellman}
(\mathcal{T}V)(z,z')
= \max
\left\{
\mathbf{1}_{z=z'}, \;
\gamma \mathbb{E}_{z_1\sim P_\beta(\cdot|z)} V(z_1,z')
\right\}.
\end{equation}
%
The self-anchor assigns unit reachability to a state that already satisfies the goal. In training, we identify such pairs using synchronized observations. When the current fused latent is sampled as the goal, each modality-specific latent from that timestep receives a target of one because both represent the same underlying state, even though their encoded vectors may differ. For the remaining sampled goals, we bootstrap through the observed next transition.
The recursive term in Eq.~\ref{eq:bellman} propagates this supervision through offline transitions, inducing an asymmetric notion of temporal connectivity.

\begin{proposition} \label{prop:contraction}
For a fixed latent encoder, the Bellman operator defined in Eq.~(\ref{eq:bellman}) is a $\gamma$-contraction under the supremum norm. Consequently, it admits a unique fixed point $V^*$, and repeated application of the operator converges to $V^*$.
\end{proposition}

\begin{proof}
The proof follows a standard contraction argument and is deferred to
Appendix~\ref{appendix:proofs}.
\end{proof}

We approximate $V$ using a neural estimator $V_\psi:\mathcal Z\times\mathcal Z\rightarrow[0,1]$ operating on the latent pair $[z,z']$. Training minimizes the Bellman residual

\begin{equation}
\label{eq:reach_loss}
\mathcal L_V
=
\mathbb E_{(z,z',z_1)}
\left[
\left(
V_\psi(z,z')
-
y(z,z')
\right)^2
\right].
\end{equation}
where the bootstrap target is

\begin{equation}
\label{eq:bootstrap_target}
y(z,z')
=
\mathbf 1_{z=z'}
+
\left(1-\mathbf 1_{z=z'}\right)
\gamma V_{\bar\psi}(z_1,z').
\end{equation}
Here $V_{\bar\psi}$ denotes a slowly updated Polyak-averaged target network used to stabilize temporal bootstrapping \cite{fujimoto2018addressing}.

Unlike geometric similarity measures, the learned reachability function captures the directional connectivity induced by the offline behavior policy. Consequently, latent observations that are dynamically inconsistent with previously observed trajectories receive low reachability scores even when they remain close in Euclidean feature space. Informally, $V(z, z')$ is the discounted likelihood that a trajectory beginning at $z$ encounters $z'$ under the behavior policy. REACH leverages this policy-aware notion of connectivity in two ways: first, as a supervisory signal for learning modality-specific representations, and second, as a trust estimate for inference-time sensor fusion.

\subsection{Encoder Objectives}
\label{subsec:encoder_objectives}

We jointly learn modality-specific encoders $\{E_\ell\}_{\ell=1}^N$, a forward dynamics model $g_\theta : \mathcal{Z} \times \mathcal{A} \rightarrow \mathcal{Z}$, an inverse dynamics model $f_\phi : \mathcal{Z} \times \mathcal{Z} \rightarrow \mathcal{A}$, and a reachability estimator $V_\psi$ using a combination of representation, dynamics, and reachability-consistency objectives. Each loss is computed independently on per-modality latents $z_t^\ell = E_\ell(o_t^\ell)$ and then averaged across modalities, ensuring that every sensor-specific representation is individually predictive of dynamics, actions, and reachability structure.

\paragraph{Forward dynamics.}
The forward model predicts the fused next latent state given the modality-specific representations:
\begin{equation}
\label{eq:fd}
\mathcal{L}_{\mathrm{fd}}
=
\frac{1}{N} \sum_{\ell=1}^N
\mathbb{E}_{\mathcal{D}}
\left[
\left\| g_\theta(z_t^\ell, a_t) - \bar z_{t+1} \right\|_2^2
\right].
\end{equation}
The target fused latent is the average of the retained modality-specific latent representations,
$\bar{z}_{t+1}=\frac{1}{|\mathcal{M}|}\sum_{\ell\in\mathcal{M}} z_{t+1}^\ell,$
where $\mathcal{M}\subseteq\{1,\ldots,N\}$ denotes the modalities retained after stochastic modality dropout \cite{skand2024simple}. This simple averaging scheme reduces overreliance on specific sensing modalities, promotes modality-invariant embeddings without explicit alignment losses, and improves robustness to missing or dropped sensors by encouraging redundant modalities to learn consistent representations. It is used only for representation learning; inference uses the proposed trust-weighted fusion.

\paragraph{Inverse dynamics.}
The inverse model predicts the action that connects each modality-specific current latent to the fused next latent:
\begin{equation}
\label{eq:id}
\mathcal{L}_{\mathrm{id}}
=
\frac{1}{N} \sum_{\ell=1}^N
\mathbb{E}_{\mathcal{D}}
\left[
\left\| f_\phi(z_t^\ell, \bar z_{t+1}) - a_t \right\|_2^2
\right].
\end{equation}
This objective aligns each modality with the action semantics of the behavior policy $\pi_\beta$, encouraging representations to preserve information relevant for distinguishing behavior-supporting actions in the offline dataset.

\paragraph{Reachability consistency.}
The reachability estimator $V_\psi$ is trained to satisfy the Bellman recursion in Section~\ref{sec:reachability}:
\begin{equation}
\label{eq:bellman_loss}
\mathcal{L}_{V}
=
\frac{1}{N}\sum_{\ell=1}^{N}
\mathbb{E}
\left[
\left(
V_\psi(z_t^\ell,z_g)
-
y(z_t^\ell,z_g)
\right)^2
\right],
\end{equation}
where $y$ is the target from Eq.~\ref{eq:bootstrap_target}. This objective induces a latent-space geometry based on asymmetric temporal reachability under the behavior policy rather than metric similarity.

\paragraph{Joint training objective.}
The final objective is given by a weighted combination of the above terms:
\begin{equation}
\label{eq:total}
\mathcal{L}_{\mathrm{enc}} =
\lambda_{\mathrm{fd}} \mathcal{L}_{\mathrm{fd}}
+
\lambda_{\mathrm{id}} \mathcal{L}_{\mathrm{id}}
+
\lambda_V \mathcal{L}_{V},
\end{equation}
where $(\lambda_{\mathrm{fd}}, \lambda_{\mathrm{id}}, \lambda_V) \!>\! 0$ are hyperparameters (see Appendix~\ref{app:hyperparameters}). Collectively, these objectives enforce complementary structure: $\mathcal{L}_{\mathrm{fd}}$ captures local temporal consistency, $\mathcal{L}_{\mathrm{id}}$ preserves action-discriminative information, and $\mathcal{L}_{V}$ shapes the latent space according to asymmetric reachability under the dataset.

\subsection{Downstream Policy Learning} \label{sec:downstream_policy_learning}
Once the representation-learning objectives converge, we freeze the per-modality encoders $\{E_k\}$, the forward model $g$, and the inverse model $f$. The fused latent $\bar z_t$ produced by the inference-time fusion mechanism serves as input to a downstream offline reinforcement learning algorithm, with no gradients propagated back into the representation. Throughout this work we evaluate REACH using both Behavior Cloning (BC) and Implicit Q-Learning (IQL), although the representation is independent of the specific offline policy optimization algorithm. Neither the representation nor the fusion mechanism depends on this choice; any offline method that respects a KL constraint of the form~\eqref{eq:kl_constraint} composes with REACH in the same way. This two-stage training procedure decouples representation learning from reward optimization and the following two properties are worth noting here.

\paragraph{Reward-agnostic representation.} REACH's learning objectives reference reachability, forward dynamics, and inverse dynamics --- none of which depend on the environment's reward function. The learned latent space is therefore \emph{reward-agnostic}: a single frozen representation supports any downstream reward whose optimal behavior remains within the support of the offline dataset. Proposition~\ref{prop:transfer} (below) makes this statement quantitative by bounding the error between the reachability function $V^{\pi_\beta}$ estimated under the behavior policy and the reachability function $V^\pi$ of any KL-constrained deployment policy; the same $V$ is thus a valid inference-time fusion signal for the entire family of policies that KL-constrained offline RL methods produce. We also empirically verify this claim through a controlled reward-relabeling study on a 2D navigation task in Appendix \ref{sec:reward_relabeling_experiment}.



\paragraph{Post-hoc reachability adaptation.} The reachability function $V^{\pi_\beta}$ learned by REACH is specific to the behavior policy, whereas the forward and the inverse dynamics models depend only on environment dynamics and observation statistics and are therefore policy-independent. If a downstream policy $\pi$ drifts from $\pi_\beta$ within the KL bound, a policy-adapted reachability estimate can be obtained without re-encoding by applying fixed-point iteration to a policy-specific Bellman operator that uses the frozen forward model to predict the next latent, $z_1 = g_\theta(z, \pi(z))$, updating only the value head. We do not use this adaptation in our experiments; instead, Proposition~\ref{prop:transfer} bounds the error of $V^{\pi_\beta}$ relative to $V^\pi$ under the KL constraint, and we find the frozen $V^{\pi_\beta}$ sufficient for inference-time fusion. Nevertheless, this architectural separation makes post-hoc adaptation possible at essentially the cost of retraining only the value head, providing a natural extension when policy drift exceeds the theoretical regime.

\begin{proposition}[KL-constrained policy transfer]
\label{prop:transfer}
Let $\pi$ be any policy satisfying
\[
D_{\mathrm{KL}}
\bigl(
\pi(\cdot\mid z)
\,\|\, 
\pi_\beta(\cdot\mid z)
\bigr)
\le
\epsilon,
\qquad
\forall\,z\in\mathcal Z,
\]
and let $V^\pi$ and
$V^*:=V^{\pi_\beta}$ denote the fixed points of the
Bellman operators induced by $\pi$ and $\pi_\beta$,
respectively. Then
\[
\|V^\pi-V^*\|_\infty
\le
\frac{\gamma}{1-\gamma} \sqrt{\frac{\epsilon}{2}}.
\]
\end{proposition}

\begin{proof}
The proof follows a standard Bellman perturbation argument and is deferred to Appendix~\ref{appendix:proofs}.
\end{proof}

Proposition~\ref{prop:transfer} quantifies how deviations from the behavior policy affect the underlying reachability function. The bound depends on both the policy divergence and the discount factor. A larger discount factor assigns greater importance to states farther along a trajectory, allowing differences in action selection to influence reachability over a longer horizon. The result concerns the reachability functions under a fixed latent representation and the stated per-state KL constraint assumption.
Additional errors may arise from function approximation and limited coverage of the offline dataset. Thus, post-hoc adaptation remains a promising direction for addressing larger policy shifts.

\subsection{Trust-Weighted Fusion at Deployment}
\label{subsec:trust_fusion}

During representation learning, fused latents are constructed by averaging ( Section~\ref{subsec:encoder_objectives}), which treats all modalities symmetrically. While appropriate for clean offline data, this strategy cannot distinguish reliable observations from corrupted ones at deployment, causing corrupted modality latents to shift the fused representation away from the data manifold on which the downstream policy was trained. To address this limitation, REACH replaces masked averaging with a \emph{trust-weighted} fusion mechanism whose weights are derived from the learned reachability function.

\begin{figure}[H]
    \centering
    \includegraphics[width=0.9\linewidth]{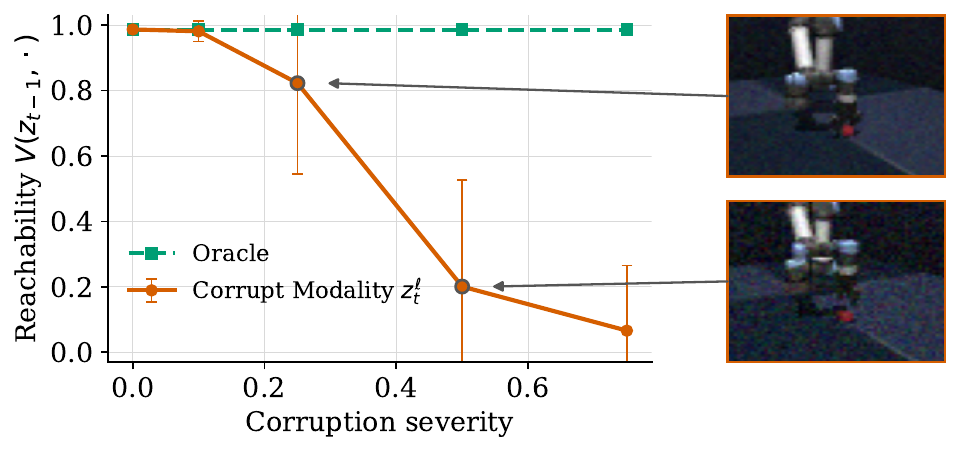}
    \caption{Reachability implicitly detects sensor corruption. As Gaussian corruption applied to one sensor increases, the reachability score assigned to its latent representation decreases monotonically, while the average reachability of the remaining clean modalities remains close to 1.0. Despite being trained only on clean offline trajectories, the learned reachability function naturally separates corrupted from uncorrupted observations, motivating its use as the trust signal for deployment-time fusion.}
    \label{fig:reach_trust_under_corruption}
\end{figure}

The key observation is that if the previous fused latent $\bar z_{t-1}$ lies on the behavior manifold, then a clean modality observation should produce a latent that is dynamically consistent with it and therefore receive a high reachability score. Conversely, sensor corruption typically produces a latent that is inconsistent with the dynamics represented in the offline dataset, resulting in a low reachability score. Reachability thus provides a data-driven measure of sensor trustworthiness without requiring examples of corrupted observations during training. Figure \ref{fig:reach_trust_under_corruption} illustrates this behavior empirically: as the corruption applied to one modality increases, its reachability score decreases monotonically, while the scores assigned to the remaining clean modalities remain largely unchanged. Intuitively, sensor corruption perturbs an observation away from this learned trajectory manifold, making the corrupted latent difficult to reach from the previous belief and therefore lowering its estimated reachability.

Formally, given the previous fused latent $\bar z_{t-1}$, the modality-specific latents $\{z_t^\ell = E_\ell(o_t^\ell)\}_{\ell=1}^{N}$, and the one-step latent prediction $\hat z_t = g(\bar z_{t-1}, a_{t-1}),$
obtained from the frozen forward dynamics model, we compute trust scores
\begin{equation}
\label{eq:trust_weights}
w_t^\ell = V(\bar z_{t-1}, z_t^\ell),
\qquad
w_t^{\hat z} = V(\bar z_{t-1}, \hat z_t),
\end{equation}
where the dynamics prediction is treated identically to an observation modality rather than as a privileged reference. The deployment latent is then obtained as 
\begin{equation}
\label{eq:trust_fusion}
\bar z_t
=
\frac{\sum_{k=1}^{N} w_t^\ell z_t^\ell + w_t^{\hat z}\hat z_t}
{\sum_{\ell=1}^{N} w_t^\ell + w_t^{\hat z}}.
\end{equation}
%
%
The fused latent is initialized as $\bar z_0=\frac{1}{N}\sum_\ell z_0^\ell$, after which Eq.~\eqref{eq:trust_fusion} operates autoregressively.

REACH differs from existing multimodal fusion methods in two structural ways. First, unlike attention-based fusion \cite{liu2023alpha}, whose weights are learned from nominal training data, REACH derives trust directly from goal-conditioned reachability, allowing dynamically inconsistent observations to receive low confidence without requiring examples of sensor corruption. Second, unlike prediction-guided fusion \cite{reichlin2026geometry}, which treats the dynamics prediction as a privileged reference, REACH treats the predicted latent $\hat z_t$ as another candidate in the fusion process. 

\begin{proposition}[Trust-weighted fusion robustness]
\label{prop:consistency}
Let $\{z_{t}^{\ell}\}_{\ell=1}^{N}$ denote the modality-specific latent representations at time $t$, partitioned into clean modalities $\mathcal C$ and corrupted modalities $\mathcal X$, with $|\mathcal C|=N_c$ and $|\mathcal X|=N_x$. Suppose the reachability function separates clean and corrupted observations in the sense that
\[
V^*(z_{t-1},z_{t}^{\ell})
\ge
V_{\mathrm{clean}},
\qquad
\ell\in\mathcal C,
\]
\[
V^*(z_{t-1},z_{t}^{\ell})
\le
V_{\mathrm{corrupt}},
\qquad
\ell\in\mathcal X,
\]
where $0\le V_{\mathrm{corrupt}} < V_{\mathrm{clean}}$.
Let $z_t^*$ denote the trust-weighted fusion of all modalities,
\[
z_t^* = \sum_{\ell=1}^{N} w_\ell z_{t}^{\ell},
\qquad
w_\ell
=
\frac{V^*(z_{t-1},z_{t}^{\ell})}
{\sum_{j=1}^{N}V^*(z_{t-1},z_{t}^{j})},
\]
and let $z_c^*$ denote the corresponding fusion restricted to clean modalities only. Then
\[
\|z_t^*-z_c^*\|
\le
\kappa
\max_{\ell\in\mathcal X,\;j\in\mathcal C}
\|z_{t}^{\ell}-z_{t}^{j}\|,
\]
where the contamination factor $\kappa$ is
\[
\kappa
=
\frac{N_xV_{\mathrm{corrupt}}}
{N_cV_{\mathrm{clean}}
+
N_xV_{\mathrm{corrupt}}} \quad .
\]
\end{proposition}
\begin{proof}
The proof is deferred to Appendix~\ref{appendix:proofs}.
\end{proof}

Proposition~\ref{prop:contraction} establishes that the reachability Bellman operator admits a unique fixed point. Proposition~\ref{prop:transfer} bounds the approximation error incurred by reusing the behavior-policy reachability estimator under KL-constrained policy optimization. Finally, Proposition~\ref{prop:consistency} shows that the trust-weighted fusion remains close to the clean-only consensus, with the deviation scaling linearly with a contamination factor that decreases as corrupted modalities become more distinguishable from clean observations.

\section{Experiments and Results} \label{experiments_and_results}

We evaluate REACH along two axes: nominal task performance under full and partial sensor availability at deployment (Section~\ref{subsec:performance}), and robustness to sensor corruption applied at deployment while training and policy remain unchanged (Section~\ref{subsec:corruption}). Both evaluations use the same set of trained policies and the same offline dataset per environment.

\subsection{Experiment Details}
\label{subsec:experimental_setup}
 
\paragraph{Environments and Datasets.}
We evaluate on three default manipulation tasks from OGBench of increasing difficulty: \emph{Cube Single}, \emph{Cube Double}, and \emph{Scene}. The first two require pick-and-place of one or two cubes into target configurations, while \emph{Scene} is a longer-horizon compositional task involving sequential interaction with a drawer, buttons, and a window. Each environment provides two RGB-D camera viewpoints, yielding four sensor streams (\texttt{rgb1}, \texttt{rgb2}, \texttt{depth1}, \texttt{depth2}) per timestep. Offline demonstrations are generated by OGBench's scripted oracle with privileged simulator state, but only the rendered RGB-D observations are recorded, so all methods learn exclusively from multimodal sensory inputs. The dataset and collection code will be released upon acceptance.

\paragraph{Training pipeline.}
All representation-learning baselines, including REACH, follow a two-stage pipeline: (1) a multimodal encoder is first pretrained on the offline dataset using its respective self-supervised objective and then frozen; (2) a downstream policy is trained on the learned representation. End-to-end (E2E) baselines instead optimize the encoder jointly with the policy from raw observations. We report results using both Behavior Cloning (BC) and Implicit Q-Learning (IQL).

\paragraph{Baselines.}
We compare REACH against five multimodal representation-learning methods, each coupled with BC and IQL downstream policies, together with end-to-end (E2E) policies trained directly from raw observations. \textbf{E2E} jointly trains per-modality CNN encoders and the policy without a pretraining stage. Besides the full-modality model (E2E--All), we train separate E2E policies for every deployment sensor subset (E2E--Specific), providing oracle baselines that are optimized specifically for each observation configuration. \textbf{MetricMM}~\citep{reichlin2026geometry} learns a metric-structured latent using temporal contrastive, latent-transition, and multimodal-invariance objectives, and fuses modalities by inverse-distance weighting to a predicted next-state embedding. \textbf{MetricMM+BC} augments MetricMM with an auxiliary behavior-cloning objective to evaluate whether this improves representation learning in the offline robot-learning regime.
\textbf{GMC} \cite{poklukar2022geometric} aligns each per-modality embedding to a joint multimodal embedding via symmetric InfoNCE contrastive learning, and fuses at inference by averaging the projected embeddings.
\textbf{CORAL} \cite{becker2023combining} fuses modalities via a context-conditioned network trained jointly with a per-modality reconstruction loss and a temporal contrastive alignment loss.
\textbf{AMDF} \cite{liu2023alpha} casts fusion as a learned attention-based Bayes filter, combining a process-model prediction with per-modality observations through uncertainty-aware attention weights in place of an explicit Kalman gain.
\textbf{REACH} (ours) trains per-modality encoders with forward dynamics, inverse dynamics,
and goal-conditioned reachability objectives under modality dropout, then fuses available
sensors at inference by weighting each by its estimated reachability from the previous fused
latent (Section~\ref{subsec:trust_fusion}); \textbf{REACH}$^{!}$ is a naive-fusion ablation
that replaces this weighting with a simple average while keeping the same pretrained encoder
and downstream policy.

\subsection{Performance under Full and Partial Sensor Availability}
\label{subsec:performance}

Each environment provides four synchronized sensor streams: two RGB cameras ($S_1$: \texttt{rgb1}, $S_2$: \texttt{rgb2}) and their corresponding depth maps ($D_1$: \texttt{depth1}, $D_2$: \texttt{depth2}). We evaluate each policy under five deployment observation settings: (i) all four modalities, matching the training configuration; (ii) a single RGB camera ($S_1$ or $S_2$); and (iii) a single viewpoint consisting of one RGB camera and its co-located depth map ($S_1{+}D_1$ or $S_2{+}D_2$). Unless otherwise specified, each result is the mean task success rate over 3 evaluation seeds, with 100 evaluation episodes per seed; standard deviations across seeds are reported in Appendix~\ref{app:complete_results}. The sensor-corruption experiments in Section~\ref{subsec:corruption} follow the same evaluation protocol at each corruption level. All methods are trained on the same offline dataset using an identical training budget and evaluated under the same protocol.

\begin{table}[t]
\centering
\scriptsize 
\setlength{\tabcolsep}{1.2pt}
\renewcommand{\arraystretch}{1.1}
\begin{tabular}{|l|cc|cc|cc|cc|cc|}
\hline
{SENSING $\rightarrow$}
& \multicolumn{2}{c|}{All}
& \multicolumn{2}{c|}{S1}
& \multicolumn{2}{c|}{S2}
& \multicolumn{2}{c|}{S1+D1}
& \multicolumn{2}{c|}{S2+D2} \\
\hline
\textbf{CUBE SINGLE} & BC & IQL & BC & IQL & BC & IQL & BC & IQL & BC & IQL\\
\hline
E2E - All            & $0.83$ & $0.96$ & $0.00$ & $0.00$ & $0.00$ & $0.00$ & $0.00$ & $0.00$ & $0.00$ & $0.00$ \\
E2E - Specific & -- & -- & $0.90$ & $0.94$ & $0.94$ & $0.94$ & $0.87$ & $0.94$ & $0.91$ & $0.95$ \\
\hline
MetricMM                  & $0.69$ & $0.77$ & $0.27$ & $0.27$ & $0.34$ & $0.32$ & $0.41$ & $0.62$ & $0.53$ & $0.62$ \\
MetricMM+BC               & \underline{$0.90$} & $0.88$ & $0.23$ & $0.22$ & $0.29$ & $0.36$ & $0.47$ & $0.36$ & $0.23$ & $0.60$ \\
GMC                       & \underline{$0.83$} & $0.78$ & $0.47$ & $0.36$ & $0.34$ & $0.29$ & $0.58$ & $0.51$ & $0.59$ & $0.47$ \\
CORAL                     & \underline{$\mathbf{0.93}$} & $0.93$ & $0.00$ & $0.00$ & $0.00$ & $0.00$ & $0.00$ & $0.00$ & $0.00$ & $0.00$ \\
AMDF                      & \underline{$0.92$} & $0.94$ & $0.00$ & $0.00$ & $0.00$ & $0.00$ & $0.00$ & $0.00$ & $0.00$ & $0.00$ \\
REACH$^!$      & \underline{$\mathbf{0.93}$} & $0.94$ & $\mathbf{0.88}$ & $0.86$ & $\mathbf{0.88}$ & $\mathbf{0.90}$ & \underline{$\mathbf{0.92}$} & $0.88$ & $0.76$ & $0.83$ \\
REACH                     & \underline{$\mathbf{0.93}$} & $\mathbf{0.95}$ & $0.85$ & $\mathbf{0.88}$ & $0.87$ & $0.88$ & \underline{$0.90$} & \underline{$\mathbf{0.94}$} & $\mathbf{0.77}$ & $\mathbf{0.86}$ \\
\hline
\hline
\textbf{CUBE DOUBLE} & BC & IQL & BC & IQL & BC & IQL & BC & IQL & BC & IQL\\
\hline
E2E - All            & $0.55$ & $0.74$ & $0.00$ & $0.00$ & $0.00$ & $0.00$ & $0.00$ & $0.00$ & $0.00$ & $0.00$ \\
E2E - Specific & -- & -- & $0.39$ & $0.53$ & $0.45$ & $0.53$ & $0.32$ & $0.42$ & $0.39$ & $0.50$ \\
\hline
MetricMM                  & $0.04$ & $0.04$ & $0.00$ & $0.00$ & $0.00$ & $0.00$ & $0.01$ & $0.01$ & $0.00$ & $0.01$ \\
MetricMM+BC               & $0.30$ & $0.39$ & $0.00$ & $0.00$ & $0.01$ & $0.02$ & $0.05$ & $0.13$ & $0.06$ & $0.08$ \\
GMC                       & $0.50$ & $0.48$ & $0.06$ & $0.05$ & $0.02$ & $0.04$ & $0.17$ & $0.16$ & $0.10$ & $0.10$ \\
CORAL                     & $0.23$ & $0.19$ & $0.00$ & $0.00$ & $0.00$ & $0.00$ & $0.00$ & $0.00$ & $0.00$ & $0.00$ \\
AMDF                      & $0.28$ & $0.29$ & $0.00$ & $0.00$ & $0.00$ & $0.00$ & $0.00$ & $0.00$ & $0.00$ & $0.00$ \\
REACH$^!$      & \underline{$\mathbf{0.61}$} & \underline{$0.80$} & $0.27$ & \underline{$0.58$} & $\mathbf{0.39}$ & \underline{$0.57$} & $\mathbf{0.43}$ & \underline{$\mathbf{0.72}$} & $0.27$ & \underline{$0.56$} \\
REACH                     & \underline{$0.56$} & \underline{$\mathbf{0.89}$} & $\mathbf{0.31}$ & \underline{$\mathbf{0.63}$} & $0.35$ & \underline{$\mathbf{0.60}$} & \underline{$0.39$} & \underline{$0.70$} & $\mathbf{0.32}$ & \underline{$\mathbf{0.60}$} \\
\hline
\hline
\textbf{SCENE} & BC & IQL & BC & IQL & BC & IQL & BC & IQL & BC & IQL\\
\hline
E2E - All            & $0.82$ & $0.84$ & $0.00$ & $0.00$ & $0.00$ & $0.00$ & $0.00$ & $0.00$ & $0.00$ & $0.00$ \\
E2E - Specific & -- & -- & $0.81$ & $0.78$ & $0.88$ & $0.85$ & $0.85$ & $0.85$ & $0.80$ & $0.69$ \\
\hline
MetricMM                  & $0.17$ & $0.11$ & $0.00$ & $0.00$ & $0.01$ & $0.01$ & $0.04$ & $0.01$ & $0.03$ & $0.01$ \\
MetricMM+BC               & $0.60$ & $0.61$ & $0.00$ & $0.01$ & $0.08$ & $0.07$ & $0.08$ & $0.02$ & $0.05$ & $0.08$ \\
GMC                       & $0.65$ & $0.63$ & $0.04$ & $0.09$ & $0.04$ & $0.08$ & $0.29$ & $0.39$ & $0.05$ & $0.03$ \\
CORAL                     & $0.57$ & $0.61$ & $0.00$ & $0.00$ & $0.00$ & $0.00$ & $0.00$ & $0.00$ & $0.00$ & $0.00$ \\
AMDF                      & $0.74$ & $0.40$ & $0.00$ & $0.00$ & $0.00$ & $0.00$ & $0.00$ & $0.00$ & $0.00$ & $0.00$ \\
REACH$^!$      & \underline{$\mathbf{0.94}$} & \underline{$0.94$} & $\mathbf{0.54}$ & $0.58$ & $0.61$ & $0.81$ & $\mathbf{0.72}$ & \underline{$\mathbf{0.85}$} & $0.68$ & \underline{$0.90$} \\
REACH                     & \underline{$0.93$} & \underline{$\mathbf{0.95}$} & $0.49$ & $\mathbf{0.63}$ & $\mathbf{0.64}$ & \underline{$\mathbf{0.87}$} & $\mathbf{0.72}$ & $0.83$ & $\mathbf{0.74}$ & \underline{$\mathbf{0.91}$} \\
\hline
\end{tabular}
\caption{Task success rates under full and partial sensor availability. Policies are evaluated using all sensors (\textbf{All}), a single RGB camera ($S_1$ or $S_2$), or a single viewpoint consisting of one RGB camera and its co-located depth sensor ($S_1{+}D_1$ or $S_2{+}D_2$). \textbf{Bold} indicates the best-performing method (excluding the E2E baselines) in each deployment setting; an \underline{underline} indicates that the method outperforms the corresponding E2E baselines.}
\label{tab:main_result}
\end{table}

\begin{figure*}[t]
    \centering
    \includegraphics[width=0.9\textwidth]{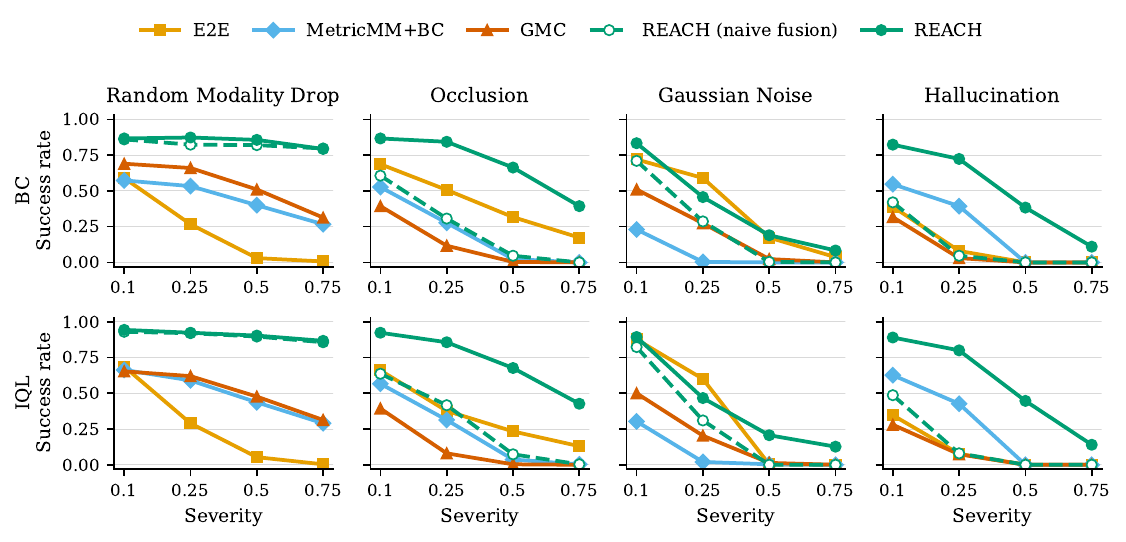}
    \caption{Average task success as a function of deployment-time corruption severity.}
    \label{fig:mean_corruption_eval}
\end{figure*}

\paragraph{Results.}
Table~\ref{tab:main_result} compares downstream BC and IQL performance under full and partial sensor availability. Three consistent trends emerge across all three manipulation tasks. First, REACH matches or exceeds end-to-end (E2E) policies under the full multimodal setting (\textbf{All}), demonstrating that learning modality-independent latent representations incurs little or no loss in nominal task performance despite decoupling representation learning from downstream policy optimization. In many settings, REACH achieves the highest overall success rate while being trained only once on the complete multimodal dataset.

Second, policies trained end-to-end with all modalities exhibit poor robustness when evaluated with missing sensors. Although these policies perform well when all four streams are available, performance often deteriorates sharply once one or more modalities are withheld, indicating a strong reliance on the specific sensor configuration observed during training. In contrast, REACH methods degrade gracefully across all partial-observation settings ($S_1$, $S_2$, $S_1{+}D_1$, and $S_2{+}D_2$), consistently maintaining substantially higher success rates than E2E policies trained on the full sensor suite.


Finally, REACH achieves competitive performance with E2E-All under full sensing, while E2E-Specific achieves higher success rates in some partial-sensing settings. However, unlike the subset-specific E2E-Specific baseline, which require retraining a separate policy for every deployment configuration, REACH learns a single representation from the complete multimodal dataset and generalizes across all deployment settings without additional optimization. This suggests that the proposed representation objectives encourage each modality to encode task-relevant information independently, rather than relying on complementary observations that may be unavailable at deployment.


The comparison between REACH and REACH$^{!}$ provides an additional insight into the proposed fusion mechanism. REACH$^{!}$ replaces trust-weighted fusion with naive averaging while retaining the same learned representation, yet remains competitive under partial sensor availability. This behavior is expected: when the remaining modalities are clean, they all receive similarly high reachability scores, so trust-weighted fusion reduces to an approximately uniform average. These results therefore suggest that robustness to missing modalities arises primarily from the learned representation itself, while the proposed trust-weighting behaves consistently with its design by assigning comparable confidence to dynamically consistent observations.

\subsection{Robustness under Sensor Corruption}
\label{subsec:corruption}

Using the same policies trained in Section~\ref{subsec:performance}, we evaluate deployment robustness under four sensor corruption protocols while keeping both the offline dataset and learned policies fixed. Specifically, we consider (i) \emph{random modality drop}, where each sensor stream is independently removed from fusion with probability $p_{\mathrm{drop}}$ while ensuring that at least one modality remains available; (ii)  \emph{random occlusion}, where each sensor is independently corrupted by a randomly positioned square mask with probability $p_{\mathrm{occ}}$; (iii) \emph{additive Gaussian sensor noise}, scaled independently for each modality according to its value range with severity parameter $p_{\mathrm{fac}}$; and (iv) \emph{hallucination}, where dropped modalities are instead replaced by stale observations and remain in the fusion process, simulating a frozen sensor that continues to report plausible but incorrect measurements. Complete protocol specifications and results are provided in Appendix~\ref{app:corruption}.

\paragraph{Results.}
Figure~\ref{fig:mean_corruption_eval} reports task success as corruption severity increases under the four deployment-time corruption protocols. Across most corruption types, REACH consistently degrades more gracefully than end-to-end and existing multimodal representation learning baselines, maintaining substantially higher success rates over a broad range of corruption levels.
The contrast between \emph{random modality drop} and \emph{hallucination} is particularly informative. Under random modality drop, REACH and its naive-fusion variant REACH$^{!}$ perform similarly and exhibit only a modest loss in performance. Since the remaining observations are clean, they receive comparable reachability scores and trust-weighted fusion naturally reduces to nearly uniform averaging, while occasional access to multiple modalities continually corrects single-view ambiguities. In contrast, hallucination injects plausible but stale observations into the fusion process rather than removing them. Here, REACH$^{!}$ deteriorates substantially because naive averaging assigns equal weight to corrupted and clean observations, whereas REACH suppresses inconsistent latents through reachability-based weighting. Similar trends are observed under Gaussian noise and random occlusion, where REACH consistently outperforms both existing baselines and REACH$^{!}$.
Overall, these results are consistent with Proposition~\ref{prop:consistency}, which predicts that the fused latent remains close to the clean-only consensus whenever corrupted observations receive systematically lower reachability scores than clean ones.

\begin{figure}[t]
  \centering
  \begin{subfigure}[t]{0.57\linewidth}
    \centering
    \includegraphics[width=\linewidth]{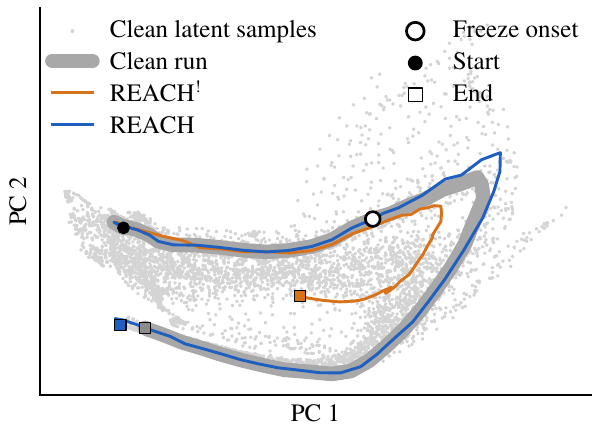}
    \caption{Fused latent trajectories.}
    \label{fig:fusion_trajectories}
  \end{subfigure}\hfill
  \begin{subfigure}[t]{0.42\linewidth}
    \centering
    \includegraphics[width=\linewidth]{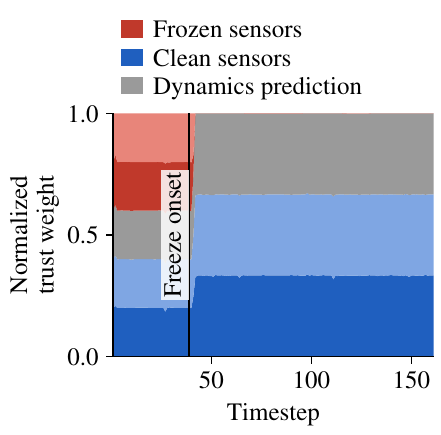}
    \caption{Trust weights over time.}
    \label{fig:fusion_weights}
  \end{subfigure}
  \caption{Persistent sensor freezing on Cube Double. Both RGB and depth streams of camera~2 freeze mid-episode. Both RGB and depth streams of camera~2 freeze mid-episode, as indicated by the open circle in (a) and the dark vertical line in (b).
  (a) Fused latent trajectories projected onto the first two principal components fitted on 50 clean episodes (light grey). The thick grey curve denotes a clean rollout from the same initial state, shown alongside REACH and REACH$^!$ under identical sensor failures. While REACH closely follows the clean trajectory, REACH$^!$ progressively deviates from it.
  (b) Normalized trust weights of the four sensor embeddings and the dynamics prediction. Within a few steps of the failure, REACH suppresses both frozen streams and redistributes their weights approximately equally among the two remaining sensor streams and the dynamics prediction.}
  \label{fig:fusion_under_corruption}
\end{figure}

\paragraph{Persistent sensor freezing.}
We additionally investigate whether REACH can identify temporally inconsistent observations when sensors continue to report previously valid measurements. We freeze both the RGB and depth streams of camera~2 at an intermediate timestep for the remainder of the episode. REACH and REACH$^!$ share the same pretrained encoders and IQL policy and differ only in their deployment-time fusion rule.

Figure~\ref{fig:fusion_under_corruption} illustrates a representative episode on Cube Double. Before freezing, all five fusion candidates receive approximately equal weights. As the robot moves, the frozen observations become increasingly inconsistent with the evolving fused state.
Within a few timesteps, their weights approach zero, with the two remaining sensor streams and the dynamics prediction each receiving approximately one-third of the total weight. Consequently, REACH closely follows the clean latent trajectory, while naive fusion progressively deviates from it. Across 50 episodes, the two frozen sensors jointly receive an average of only $2\%$ of the total fusion weight following failure. The mean distance of the fused representation from clean latent samples is approximately ten times larger under naive fusion than under REACH. REACH achieves a success rate of $0.66$, compared with $0.00$ for REACH$^!$. These results suggest that reachability-based weighting can limit the accumulation of representation errors under persistent sensor corruption.

\subsection{Ablation}
To distinguish the contribution of reachability supervision during representation learning from that of reachability-based weighting at deployment, we additionally train a variant without the reachability objective, retaining both forward and inverse dynamics objectives and the same modality-dropout mechanism. We evaluate both representations using uniform averaging and inverse-distance weighting (IDW), the prediction-anchored fusion mechanism used by MetricMM. For each representation, we keep the downstream policy fixed across fusion rules.

\begin{table}[t]
    \centering
    \small
    \setlength{\tabcolsep}{5pt}
    \begin{tabular}{llcc}
        \toprule
        Representation & Fusion & IQL & BC \\
        \midrule
        REACH & Reachability & 0.89 & 0.56 \\
              & IDW          & 0.73 & 0.60 \\
              & Uniform      & 0.80 & 0.61 \\
        \midrule
        w/o Reachability & IDW     & 0.12 & 0.15 \\
                         & Uniform & 0.35 & 0.29 \\
        \bottomrule
    \end{tabular}
    \caption{Effect of reachability supervision and deployment-time
    fusion on Cube Double. Entries denote success rates with all
    sensors available.}
    \label{tab:reachability_fusion_ablation}
\end{table}

As shown in Table~\ref{tab:reachability_fusion_ablation}, removing reachability supervision substantially reduces success rates even when fusion is held fixed to uniform averaging (IQL: $0.80$ to $0.35$ and BC: $0.61$ to $0.29$). A similar trend holds under IDW. On the same REACH representation, reachability-based weighting further improves IQL performance over both uniform averaging and IDW, whereas BC achieves its highest success rate with uniform averaging. These results suggest that reachability supervision contributes substantially to representation learning, with the additional benefit of reachability-based fusion sometimes depending on the downstream policy. Additional ablations are in Appendix \ref{sec:appendix_ablations}.

\section{Conclusion} 
\label{sec:conclusion}

This work presents REACH, a representation-learning framework for offline multimodal reinforcement learning in which deployment-time fusion is guided by a learned reachability function rather than a structurally privileged component. Per-modality encoders trained under forward dynamics, inverse dynamics, and goal-conditioned reachability objectives produce embeddings whose consistency with the previous fused latent, evaluated through the learned reachability function, provides a data-driven trust signal at deployment. This places measurements, dynamics predictions, and the previous state estimate on equal footing under a unified notion of dynamic consistency. 
Empirically, REACH matches or exceeds end-to-end multimodal baselines under nominal sensing conditions and maintains substantially higher task performance under deployment-time sensor corruption than existing fusion methods. Theoretical analysis establishes that the deviation of the trust-weighted fusion from the clean-only consensus is bounded by the contamination factor derived in Proposition~\ref{prop:consistency}. Together with the released benchmark and baseline implementations, these results provide a framework for studying multimodal sensor fusion in robot learning.

\section{Acknowledgements}
This work was supported by the National Science Foundation (NSF), USA, under CPS grant CNS-2211599 and FRR grant IIS-2305532.

\bibliography{aaai2027}


\clearpage

\appendix

\begin{figure*}[t]
    \centering
    \includegraphics[width=0.8\textwidth]{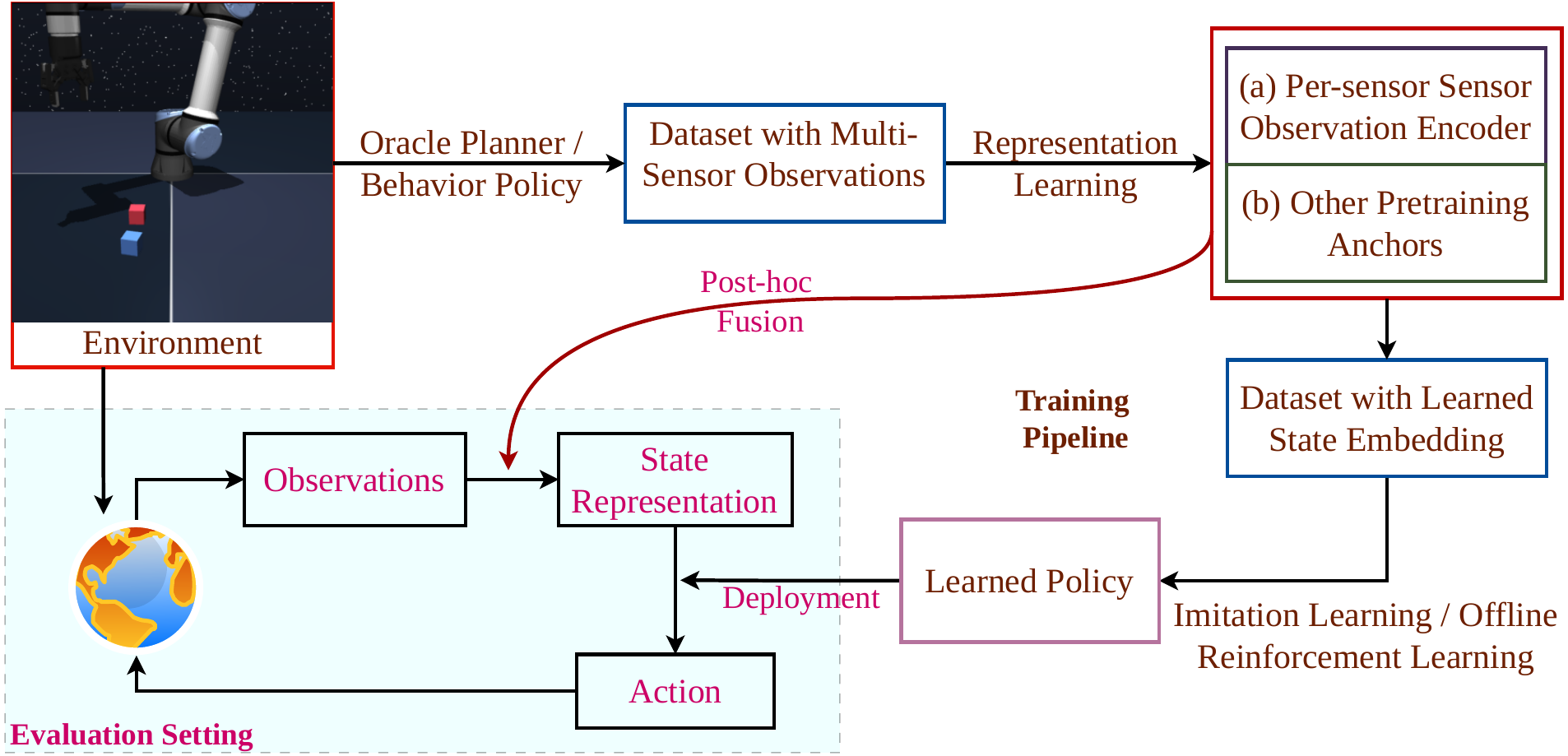}
    \caption{Overall Training and Evaluation Pipeline}
    \label{fig:trainevalpipeline}
\end{figure*}

\section{Additional Method Details}
\subsection{Problem Setting}
\label{app:problem_setting}

We study representation learning and post-hoc sensor fusion for offline robot learning in the setting illustrated in Figure~\ref{fig:trainevalpipeline}. Each environment provides multiple sensor streams (two RGB cameras and their co-located depth maps in our experiments). Demonstrations are generated by an oracle planner with privileged access to the simulator state, while only the rendered multi-sensor observations and actions are recorded. The learner therefore operates entirely from raw sensory observations and is given a fixed offline dataset of multi-sensor trajectories.

The pipeline consists of three main stages after a static replay buffer with multi-sensor observations has been made available. \emph{Representation learning} trains per-sensor encoders together with auxiliary objectives to produce a latent representation from the offline dataset. \emph{Downstream policy learning} trains a BC or offline RL policy on the frozen latent representation. Finally, during \emph{deployment}, the policy operates under possible sensor corruption. Unlike the first two stages, deployment requires a corruption-aware fusion mechanism that assigns trust to individual sensor observations. REACH addresses this stage by using the learned reachability function from the representation learning stage to estimate sensor trust that ar used to weigh each modality for fusion.

\subsection{REACH Algorithm}
\label{app:reach_algorithm}

REACH follows the three-stage pipeline above. Representation learning (Section~\ref{app:training}) jointly trains the per-sensor encoders, forward model, inverse model, and reachability function. The resulting representation is frozen for downstream policy learning (Section~\ref{app:downstream}), while deployment-time trust-weighted fusion (Section~\ref{app:deployment}) uses the learned reachability function to combine sensor observations online.

\begin{algorithm*}[t]
\caption{REACH Representation Learning (Single Optimization Step)}
\label{alg:training}
\begin{algorithmic}[1]

\REQUIRE Offline dataset $\mathcal{D}$, encoders $\{E_\ell\}_{\ell=1}^{N}$,
forward model $g$, inverse model $f$,
reachability network $V$, target network $V^{-}$,
discount factor $\gamma$,
modality-drop probability $p$,
goal sampling probabilities
$(\alpha_{\mathrm{self}},\alpha_{\mathrm{next}},\alpha_{\mathrm{shuf}})$.

\STATE Sample minibatch
$\{(o_t^{1:N},a_t,o_{t+1}^{1:N})\}\sim\mathcal D$

\FOR{$\ell=1,\ldots,N$}
    \STATE $z_t^\ell \leftarrow E_\ell(o_t^\ell)$
    \STATE $z_{t+1}^\ell \leftarrow E_\ell(o_{t+1}^\ell)$
\ENDFOR

\STATE Compute masked-average fused latents:
$\quad \bar z_t=\mathrm{Fuse}(\{z_t^\ell\};p),
\;
\bar z_{t+1}=\mathrm{Fuse}(\{z_{t+1}^\ell\};p).$
\FOR{$\ell=1,\ldots,N$}

    \STATE
    $\mathcal L_{\mathrm{fd}}^\ell
    \leftarrow
    \|g(z_t^\ell,a_t)-\bar z_{t+1}\|_2^2$

    \STATE
    $\mathcal L_{\mathrm{id}}^\ell
    \leftarrow
    \|f(z_t^\ell,\bar z_{t+1})-a_t\|_2^2$

    \STATE Sample goal
    $z_g^\ell
    \in
    \bar{z}_t,\,
      \bar z_{t+1},\,
      \mathrm{Shuffle}(\bar z_{t+1})\}$
    according to
    $(\alpha_{\mathrm{self}},
      \alpha_{\mathrm{next}},
      \alpha_{\mathrm{shuf}})$

    \STATE
    $m
    \leftarrow
    \mathbf 1[z_g^\ell=\bar{z}_t]$

    \STATE
    $y
    \leftarrow
    m
    +(1-m)\gamma
    V^{-}(z_{t+1}^\ell,z_g^\ell)$

    \STATE
    $\mathcal L_V^\ell
    \leftarrow
    \left(
    V(z_t^\ell,z_g^\ell)-y
    \right)^2$

\ENDFOR

\STATE
\[
\mathcal L
=
\frac1N
\sum_{\ell=1}^{N}
\left(
\lambda_V\mathcal L_V^\ell
+
\lambda_{\mathrm{id}}\mathcal L_{\mathrm{id}}^\ell
+
\lambda_{\mathrm{fd}}\mathcal L_{\mathrm{fd}}^\ell
\right)
\]

\STATE Update
$\{E_\ell\}$,
$g$,
$f$,
and $V$
using one gradient step on $\mathcal L$

\STATE Update target network
\[
V^{-}
\leftarrow
(1-\tau)V^{-}
+\tau V.
\]

\end{algorithmic}
\end{algorithm*}

\subsubsection{Training Procedure}
\label{app:training}

Let $\mathcal D=\{(o_t^{1:N},a_t,o_{t+1}^{1:N})\}$ denote the offline dataset. REACH jointly learns per-sensor encoders $\{E_\ell\}_{\ell=1}^N$, a forward model $g$, an inverse model $f$, and a goal-conditioned reachability function $V$. During representation learning, all losses are computed independently for each modality $\ell$ and then averaged over modalities, which forces each per-modality embedding to satisfy the objectives on its own rather than relying on the others. In addition, the fused targets ($\bar{z}_{t+1}$) at each step are created by simple masked averaging of the encoded latents for increased robustness and multimodal invariance of learned representation. Goals for the reachability loss are sampled from three categories -- the current state, the next state, and a shuffled state drawn from elsewhere in the batch. The procedure is summarized in Algorithm~\ref{alg:training}.

\subsubsection{Downstream Policy Learning}
\label{app:downstream}

After representation learning, the encoders and representation models are frozen, and the offline dataset is re-expressed in fused latent representations,
\[
\mathcal D_z=\{(\bar z_t,a_t,r_t,\bar z_{t+1})\}.
\]
All downstream policies are trained solely on this latent dataset, with no gradients propagated back into the representation.

\paragraph{Behavior Cloning.}
Behavior cloning minimizes the negative log-likelihood of the demonstrator's actions,
\begin{equation}
\mathcal{L}_{\mathrm{BC}}
=
\mathbb{E}_{(\bar z_t,a_t)\sim\mathcal D_z}
\!\left[
-\log\pi_\theta(a_t\mid\bar z_t)
\right],
\end{equation}
corresponding to the $\varepsilon=0$ limit of the KL-constrained objective introduced in Section~\ref{sec:preliminaries}.

\paragraph{Implicit Q-Learning.}
For offline reinforcement learning we adopt Implicit Q-Learning (IQL)~\citep{kostrikov2021offline}. Given latent transitions from $\mathcal D_z$, IQL learns a reward value function $V^{r}_{\zeta}$ together with an action-value functions $Q^{r}_{\phi}$,
\begin{align}
\mathcal{L}_{V^r}(\zeta)
&=
\mathbb{E}
\!\left[
L_2^\varrho
\!\left(
Q^{r}_{\phi}(\bar z_t,a_t)-V^{r}_{\zeta}(\bar z_t)
\right)
\right],
\\
\mathcal{L}_{Q^r}(\phi)
&=
\mathbb{E}
\!\left[
\left(
r_t+\gamma V^{r}_{\zeta}(\bar z_{t+1})
-
Q^{r}_{\phi}(\bar z_t,a_t)
\right)^2
\right],
\end{align}
where
$
L_2^\varrho(u)
=
|\varrho-\mathbf1[u<0]|\,u^2
$
denotes the expectile loss. Here, the superscript $r$ indicates that these are reward value functions, distinguishing them from the reachability estimation value function used in the paper. The policy is then extracted by advantage-weighted regression,
\begin{equation}
\mathcal{L}_\pi(\theta)
=
\mathbb{E}
\!\left[
-
\exp\!\big(
\beta(Q^{r}_{\phi}-V^{r}_{\zeta})
\big)
\log\pi_\theta(a_t\mid\bar z_t)
\right],
\end{equation}
where the dependence of $Q^{r}_{\phi}$ and $V^{r}_{\zeta}$ on $(\bar z_t,a_t)$ is omitted for readability.

\subsubsection{Deployment-Time Fusion}
\label{app:deployment}

During deployment, the symmetric masked-average used during representation learning is replaced by the trust-weighted fusion described in Section~\ref{subsec:trust_fusion}. At each timestep, the previous fused latent $\bar z_{t-1}$ serves as the reference state. Every candidate latent—the dynamics prediction together with the available modality embeddings—is assigned a trust score through the learned reachability function, and the current fused representation is obtained as their normalized weighted average. At the first timestep, no previous fused latent is available. We therefore initialize $\bar z_0=\frac{1}{M}\sum_{\ell=1}^{M} z_0^\ell,$
where the sum is over the available modalities. Next timestep onward, Algorithm~\ref{alg:deployment} is used unchanged.

\begin{algorithm}[t]
\caption{REACH Deployment-time Fusion}
\label{alg:deployment}
\begin{algorithmic}[1]

\STATE \textbf{Input:} Frozen encoders $\{E_\ell\}_{\ell=1}^{N}$,
forward model $g$,
reachability network $V$,
previous fused latent $\bar z_{t-1}$,
previous action $a_{t-1}$,
current observations $o_t^{1:N}$.

\STATE $\hat z_t \leftarrow g(\bar z_{t-1},a_{t-1})$

\STATE Initialize
$c_0\leftarrow\hat z_t$,
$w_0\leftarrow V(\bar z_{t-1},\hat z_t)$.

\FOR{each available modality $\ell=1,\ldots,N$}

    \STATE
    $c_\ell\leftarrow E_\ell(o_t^\ell)$

    \STATE
    $w_\ell\leftarrow
    V(\bar z_{t-1},c_\ell)$

\ENDFOR

\STATE
\[
\bar z_t
=
\frac{\sum_i w_i c_i}
{\sum_i w_i},
\]
where the summation is over the embeddings from dynamics prediction and all available modalities.

\STATE Return $\bar z_t$.

\end{algorithmic}
\end{algorithm}

\section{Experimental Details and Additional Results}
\label{app:experiments}

\subsection{Environments and Datasets}
\label{app:envs}
 
\begin{figure}[H] 
    \centering
    \begin{subfigure}[b]{0.23\textwidth}
        \centering
        \includegraphics[width=\textwidth]{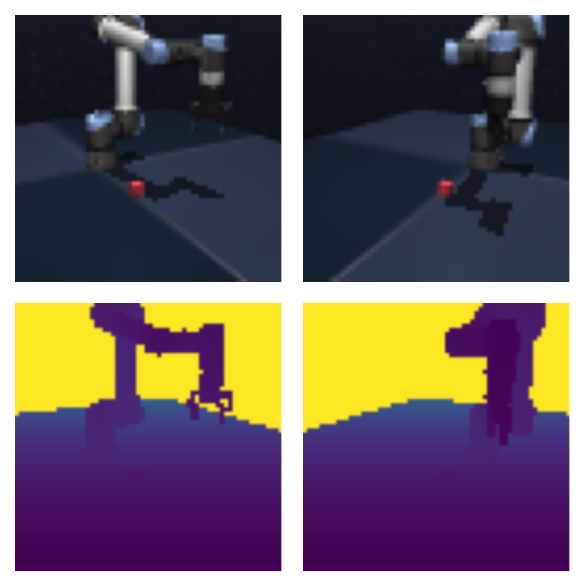}
        \caption{Multi-view RGB-D observations}
        \label{fig:cube_single_obses}
    \end{subfigure}
    \hfill
    \begin{subfigure}[b]{0.23\textwidth}
        \centering
        \includegraphics[width=\textwidth]{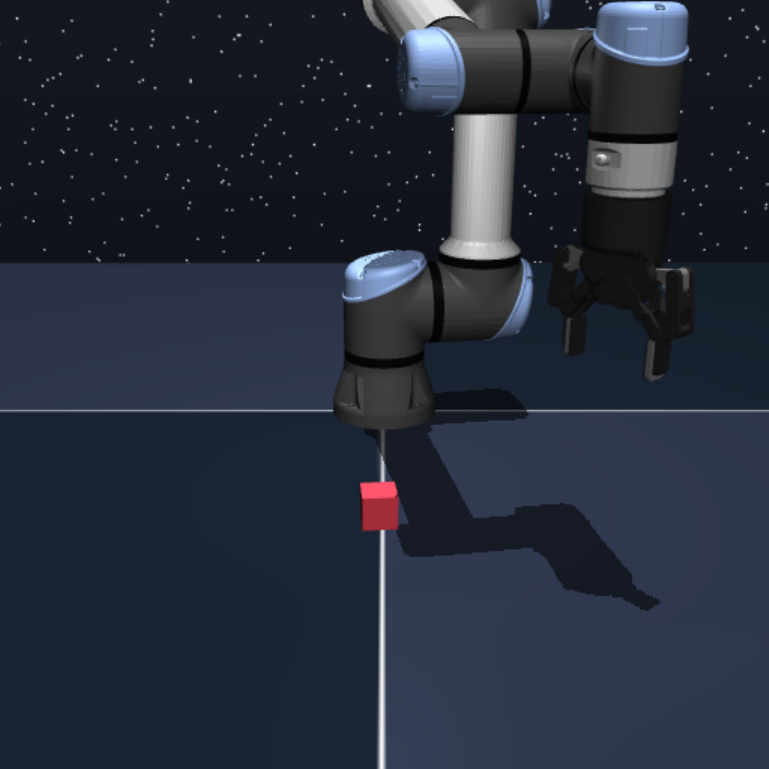}
        \caption{High-quality front-camera rendering}
        \label{fig:cube_single_front_render}
    \end{subfigure}
    \caption{Cube Single observations. (a) Multi-view RGB and depth observations at $64\times64$ resolution from two camera viewpoints (b) Corresponding high-quality front-camera render shown for visualization only. }
    \label{fig:cube_single_obses_and_render}
\end{figure}

\begin{figure}[H] 
    \centering
    \begin{subfigure}[b]{0.23\textwidth}
        \centering
        \includegraphics[width=\textwidth]{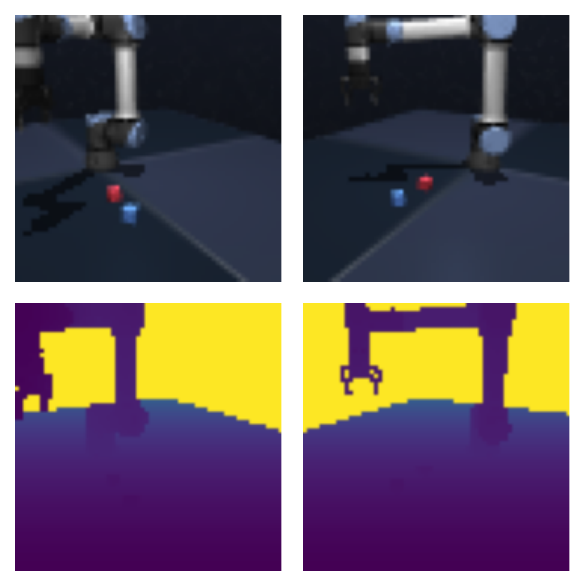}
        \caption{Multi-view RGB-D observations}
        \label{fig:cube_double_obses}
    \end{subfigure}
    \hfill
    \begin{subfigure}[b]{0.23\textwidth}
        \centering
        \includegraphics[width=\textwidth]{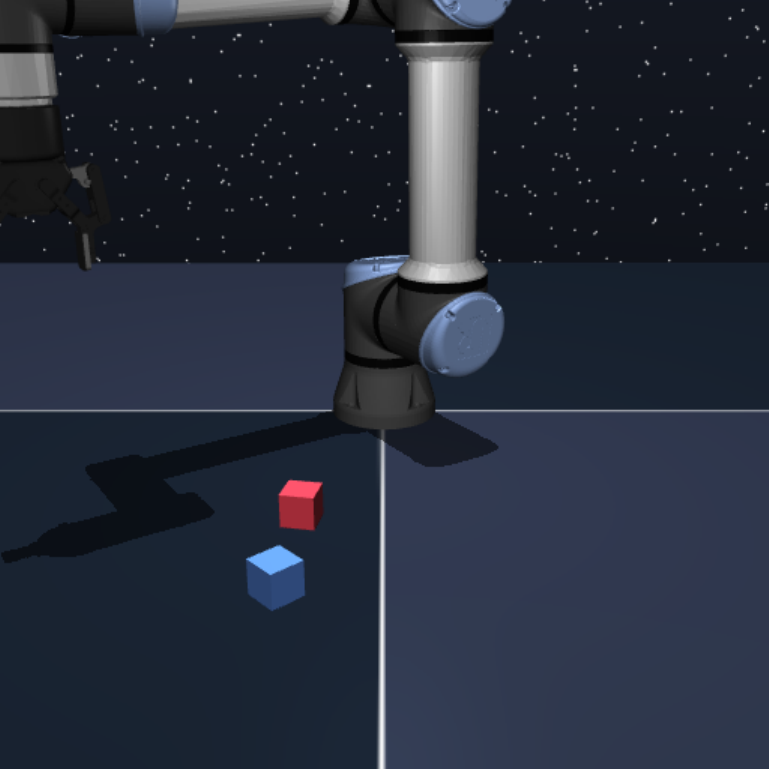}
        \caption{High-quality front-camera rendering}
        \label{fig:cube_double_front_render}
    \end{subfigure}
    \caption{Cube Double observations. (a) Multi-view RGB and depth observations at $64\times64$ resolution from two camera viewpoints (b) Corresponding high-quality front-camera render shown for visualization only. }
    \label{fig:cube_double_obses_and_render}
\end{figure}

\begin{figure}[H] 
    \centering
    \begin{subfigure}[b]{0.23\textwidth}
        \centering
        \includegraphics[width=\textwidth]{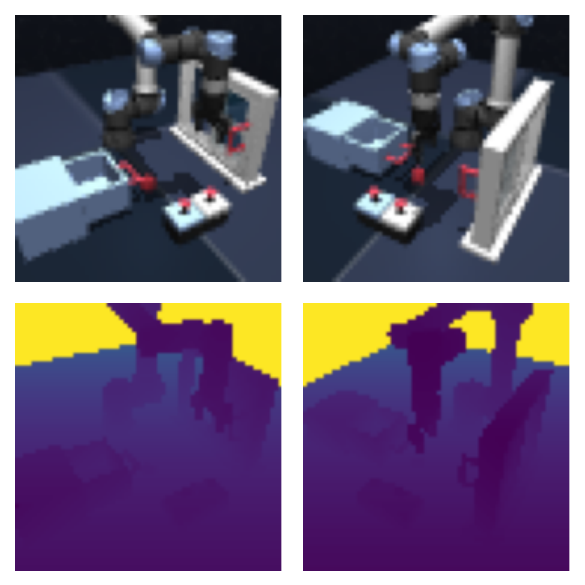}
        \caption{Multi-view RGB-D observations}
        \label{fig:scene_obses}
    \end{subfigure}
    \hfill
    \begin{subfigure}[b]{0.23\textwidth}
        \centering
        \includegraphics[width=\textwidth]{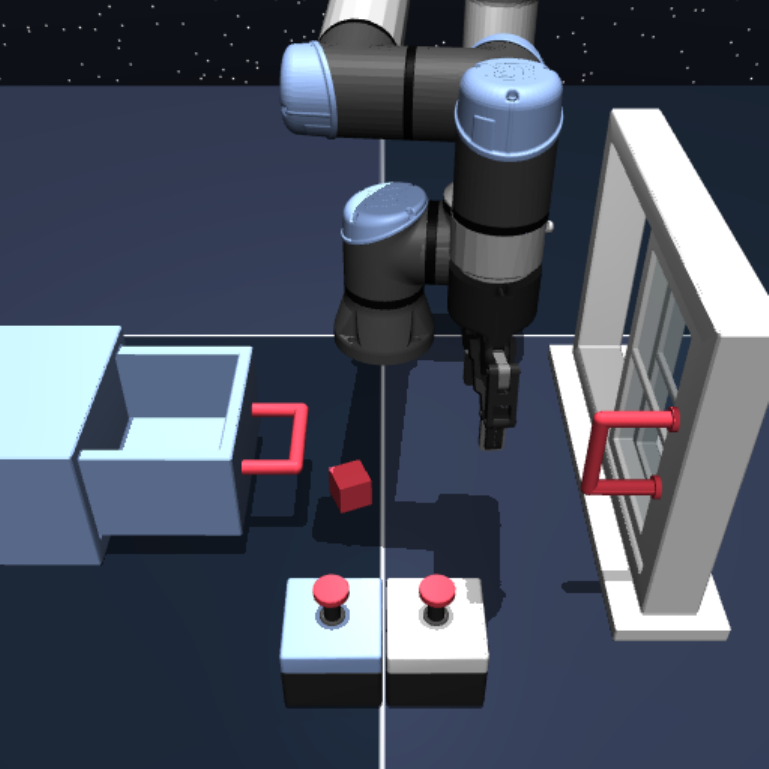}
        \caption{High-quality front-camera rendering}
        \label{fig:scene_front_render}
    \end{subfigure}
    \caption{Scene observations. (a) Multi-view RGB and depth observations at $64\times64$ resolution from two camera viewpoints (b) Corresponding high-quality front-camera render shown for visualization only. }
    \label{fig:scene_obses_and_render}
\end{figure}

We evaluate on three manipulation environments from OGBench \cite{park2025ogbench}: \emph{Cube Single}, \emph{Cube Double}, and \emph{Scene} (Figure~\ref{fig:cube_single_obses_and_render}--\ref{fig:scene_obses_and_render}). Although OGBench was designed primarily for goal-conditioned tasks, it also provides single-task variants in which training and evaluation target a fixed goal; we use these default single-task versions throughout. All three are long-horizon and provide sparse rewards.
 
The two cube tasks require pick-and-place manipulation: the agent controls a robot arm to arrange one cube (Cube Single) or two cubes (Cube Double) into designated goal configurations. The Scene task targets sequential, long-horizon reasoning over several everyday objects --- a window, a drawer, and two button locks --- where pressing a button toggles the lock state of the drawer or window. Difficulty increases from Cube Single to Cube Double primarily in manipulation complexity and horizon length (twice the pick-and-place actions), and from Cube Double to Scene in horizon length and multi-object compositional structure. Scene's default evaluation task requires a multi-step sequence: unlocking the drawer, opening it, closing it, and re-locking. The agent must therefore plan and chain several learned manipulation skills, rather than execute a single primitive.


Offline datasets are generated by OGBench's scripted oracle planner, which has privileged access to the full simulator state---object poses and goal configurations. For each transition, we render RGB and depth from both camera viewpoints at $64 \times 64$ resolution, yielding the four-modality observation ($\texttt{rgb1}, \texttt{rgb2}, \texttt{depth1}, \texttt{depth2}$) consumed by each policy. Representative sensor outputs are shown in Figures~\ref{fig:cube_single_obses}--\ref{fig:scene_obses}. The learning agent never receives this privileged state; it observes only the rendered sensor streams. 
All methods evaluated in this work were implemented in JAX and run on a single NVIDIA RTX A6000 GPU.

\subsection{Evaluation Under Corruption}
\label{app:corruption}
 
All corruption protocols are applied \emph{only at deployment}; training and the trained policies are left unmodified. Each protocol perturbs the four sensor streams independently at every timestep, and every reported result uses the same 100-episode (each for 3 different seeds) evaluation protocol as the clean setting, swept over the protocol's severity parameter. We use four protocols spanning qualitatively distinct failure modes: missing sensors, additive noise, spatial occlusion, and stuck sensors.
 
\paragraph{Random modality drop.}
At each timestep a drop-mask $d_t \in \{0,1\}^4$ is drawn with $d_t^{(\ell)} \sim \mathrm{Bernoulli}(p_{\text{drop}})$ independently per modality, resampled so that at least one modality is always retained (some agents have no defined behavior on a fully empty observation). Dropped modalities are excluded from fusion rather than replaced. Because the compared agents combine modalities differently, exclusion is realized through a shared masked-fusion interface: pretrained fusion encoders (AMDF, GMC, CORAL, MetricMM, REACH) natively accept a variable-length list of surviving encodings, and REACH additionally admits its dynamics prediction $\hat z_t$ as a candidate. The end-to-end baseline, whose policy trunk was trained on the \emph{sum} of all four per-modality encodings, cannot simply omit a term without shifting the fused representation off the scale the trunk was trained on; for it, a dropped modality's term is replaced by the mean of the kept modalities' encodings so that all four terms are still summed. This gives every method its most favorable realization of modality drop. The severity parameter is $p_{\text{drop}} \in [0,1]$.
 
\paragraph{Gaussian sensor noise.}
Zero-mean Gaussian noise is added independently to each modality and clipped to that modality's valid range,
\[
    \tilde o^{(\ell)}_t = \mathrm{clip}\big( o^{(\ell)}_t + \varepsilon^{(\ell)}_t, \ \text{valid range} \big),
    \qquad
    \varepsilon^{(\ell)}_t \sim \mathcal{N}(0, \sigma_\ell^2).
\]
Because RGB and depth occupy very different numeric ranges, a shared absolute standard deviation would be negligible on one modality and overwhelming on the other. We therefore scale the per-modality standard deviation by that modality's nominal value range, $\sigma_k = 0.1 \eta \cdot R_k$, with $R_{\text{rgb}} = 255$ and $R_{\text{depth}} = 10$ (roughly corresponding to the highest values encountered by each modality). Here the corruption severity variable $\eta$ is the swept relative noise level. 
 
\paragraph{Random occlusion.}
Independently for each modality at each timestep, with probability $p_{\text{occ}}$ an $s \times s$ square patch at a uniformly random location is zeroed,
\[
    \tilde o^{(\ell)}_t[\, i_0{:}i_0{+}s, \ j_0{:}j_0{+}s, \ \dots \,] = 0,
    \qquad (i_0, j_0) \sim \mathrm{Uniform}.
\]
The zeroed region spans all trailing channels, so the same operator applies to three-channel RGB $(H, W, C)$ and single-channel depth $(H, W)$ without special-casing, and the patch is clipped to the observation extent when $s$ exceeds a spatial dimension. The severity parameters are the per-timestep, per-modality occlusion probability $p_{\text{occ}} \in [0,1]$ and the patch side length $s$ (default $20$ pixels on the $64 \times 64$ observation).
 
\paragraph{Hallucination.}
This protocol models a frozen or disconnected sensor that keeps reporting a stale reading. At each timestep a drop-mask is drawn exactly as in the \emph{Random modality drop} protocol, and each dropped modality is replaced by an entry of $o_{\text{fake}}$,
\[
    \tilde o^{(\ell)}_t =
    \begin{cases}
        o^{(\ell)}_t & d_t^{(\ell)} = 0, \\
        o^{(\ell)}_{\text{fake}} & d_t^{(\ell)} = 1.
    \end{cases}
\]
The critical difference from random modality drop is that the affected modality is \emph{not} excluded from fusion: it is still encoded and fused, but with an out-of-context content. This is a strictly harder failure mode than a known-missing sensor, because the agent receives no signal that the reading is invalid --- the sensor appears to be reporting normally. We refer to this as \emph{hallucination}, since the corrupted stream injects plausible but incorrect state information into the fusion. The severity parameter is $p_{\text{drop}} \in [0,1]$, with the same per-timestep, per-modality semantics as random modality drop.

\begin{table}[t]
\centering
\caption{Representation learning hyperparameters used by REACH. Unless otherwise stated, the same values are used for all environments.}
\label{tab:pretraining_hparams}
\small
\begin{tabular}{ll}
\toprule
\textbf{Component} & \textbf{Hyperparameter} \\
\midrule

Encoder &
IMPALA encoder (one per modality) \\
&
Residual stack sizes: $(4,4)$ \\
&
Residual blocks per stack: $1$ \\
&
MLP hidden dims: $(256,128)$ \\
&
Latent dimension: $128$ \\

\midrule

Forward / inverse models &
MLP hidden dims: $(256,256)$ \\
&
Layer normalization: True \\
&
$\lambda_{\mathrm{fd}}=1.0$ \\
&
$\lambda_{\mathrm{id}}=1.0$ \\

\midrule

Reachability &
MLP hidden dims: $(256,256)$ \\
&
Twin value heads: $2$ \\
&
Output range: $[0,1]$ \\
&
$\lambda_V=0.5$ \quad ($0.25$ for Scene) \\
&
Discount factor $= 0.99$ \\
&
Target update $=0.005$ \\
&
Goal sampling probabilities: \\
& \quad self: $0.2$; next: $0.2$; shuffled $0.6$ \\

\midrule

Optimization &
Learning rate: $3\times10^{-4}$ \\
&
Batch size: $64$ \\
&
Modality dropout: $0.25$ \\
\bottomrule
\end{tabular}
\end{table}

\begin{table}[t]
\centering
\caption{Downstream policy learning hyperparameters. BC and IQL share all settings except the AWR temperature.}
\label{tab:policy_hparams}
\small
\begin{tabular}{lll}
\toprule
\textbf{Hyperparameter} &
\textbf{Cube} &
\textbf{Scene} \\
\midrule

Actor hidden dims &
$(256,256)$ &
$(256,256,256)$ \\

Critic hidden dims &
$(256,256)$ &
$(256,256,256)$ \\

Learning rate &
$10^{-4}$ &
$3\times10^{-4}$ \\

Batch size &
256 &
256 \\

Discount &
0.99 &
0.99 \\

Target update &
0.005 &
0.005 \\

IQL expectile &
0.7 &
0.9 \\

AWR temperature (IQL) &
1.0 &
1.0 \\

Training steps &
500k &
500k \\

\bottomrule
\end{tabular}
\end{table}

\subsection{Hyperparameters}
\label{app:hyperparameters}

This appendix summarizes the hyperparameters used in the experiments. Unless otherwise stated, the same hyperparameters are used across all environments. Downstream policy optimization uses identical architectures and optimization settings for every representation learning (pretraining) method for fair comparison. Only the Scene environment requires modest changes to network capacity and optimization hyperparameters due to its increased task complexity.

\subsubsection{Representation Learning Hyperparameters}

Table~\ref{tab:pretraining_hparams} summarizes the hyperparameters used during REACH representation learning. An independent IMPALA-style encoder is instantiated for each observation modality, while all modality embeddings share the same forward dynamics model, inverse dynamics model, and goal-conditioned reachability estimator. Unless otherwise noted, the same architecture and optimization settings are used across all tasks.

\subsubsection{Downstream Policy Hyperparameters}
After representation learning converges, all representation components are frozen and the offline dataset is re-encoded into latent representations. Downstream policies are then trained exclusively on these frozen latent embeddings using either Behavior Cloning (BC) or Implicit Q-Learning (IQL). Table~\ref{tab:policy_hparams} reports the corresponding optimization hyperparameters. BC and IQL share the same network architectures and optimization settings except for the actor objective.

\begin{figure*}[t]
\centering

\begin{subfigure}{0.8\textwidth}
    \includegraphics[width=\linewidth]{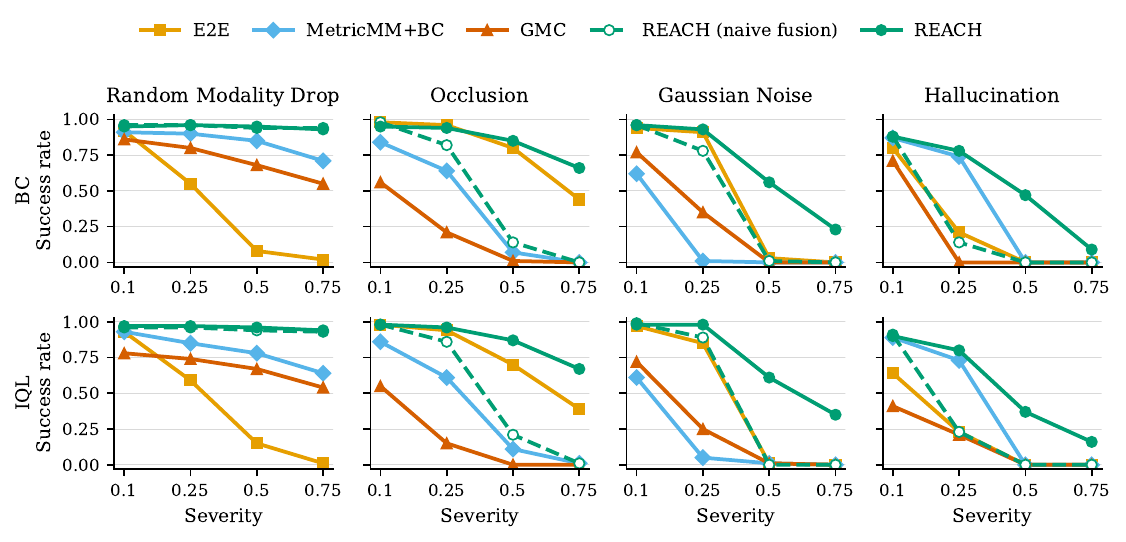}
    \caption{Cube-Single}
    \label{fig:cube_single_corruption_eval}
\end{subfigure}

\vspace{0.5em}

\begin{subfigure}{0.8\textwidth}
    \includegraphics[width=\linewidth]{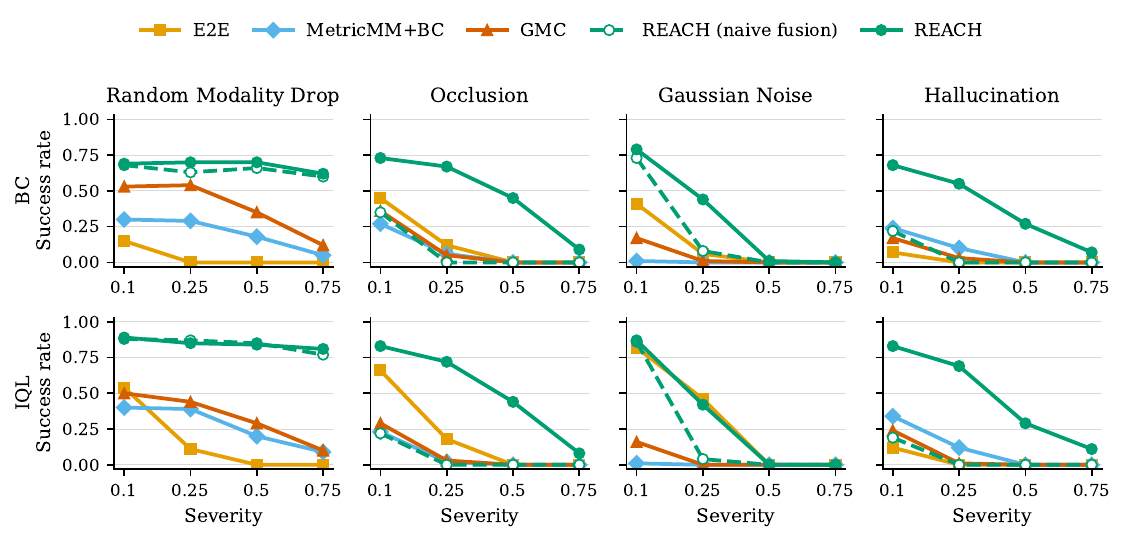}
    \caption{Cube-Double}
    \label{fig:cube_double_corruption_eval}
\end{subfigure}

\vspace{0.5em}

\begin{subfigure}{0.8\textwidth}
    \includegraphics[width=\linewidth]{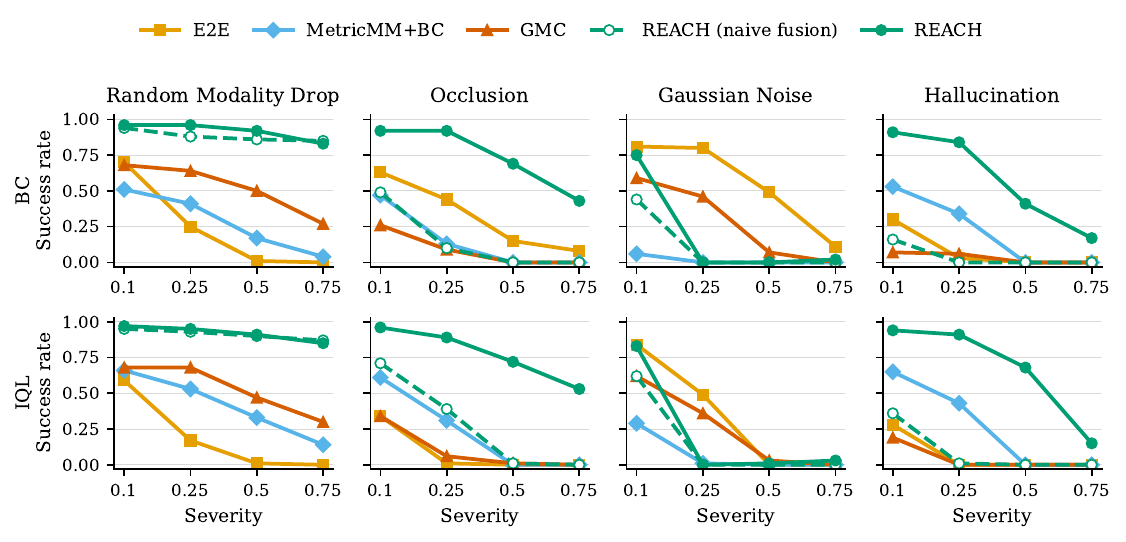}
    \caption{Scene}
    \label{fig:scene_corruption_eval}
\end{subfigure}

\caption{Evaluation under different corruption types.}
\label{fig:corruption_eval}
\end{figure*}

\begin{table*}[!h]
\centering
\caption{Complete evaluation results corresponding to Table~\ref{tab:main_result}, with mean and standard deviation across three random seeds.}
\scriptsize 
\setlength{\tabcolsep}{2.7pt}
\renewcommand{\arraystretch}{1.1}
\begin{tabular}{|l|cc|cc|cc|cc|cc|}
\hline
& \multicolumn{2}{c|}{All}
& \multicolumn{2}{c|}{S1}
& \multicolumn{2}{c|}{S2}
& \multicolumn{2}{c|}{S1+D1}
& \multicolumn{2}{c|}{S2+D2} \\
\textbf{CUBE SINGLE} & BC & IQL & BC & IQL & BC & IQL & BC & IQL & BC & IQL\\
\hline
E2E - All            & $0.83 \pm 0.01$ & $0.96 \pm 0.01$ & $0.00 \pm 0.00$ & $0.00 \pm 0.00$ & $0.00 \pm 0.00$ & $0.00 \pm 0.00$ & $0.00 \pm 0.00$ & $0.00 \pm 0.00$ & $0.00 \pm 0.00$ & $0.00 \pm 0.00$ \\
\hline
MetricMM                  & $0.69 \pm 0.02$ & $0.77 \pm 0.05$ & $0.27 \pm 0.05$ & $0.27 \pm 0.05$ & $0.34 \pm 0.03$ & $0.32 \pm 0.03$ & $0.41 \pm 0.05$ & $0.62 \pm 0.02$ & $0.53 \pm 0.02$ & $0.62 \pm 0.06$ \\
MetricMM+BC               & $0.90 \pm 0.01$ & $0.88 \pm 0.01$ & $0.23 \pm 0.03$ & $0.22 \pm 0.01$ & $0.29 \pm 0.04$ & $0.36 \pm 0.02$ & $0.47 \pm 0.04$ & $0.36 \pm 0.02$ & $0.23 \pm 0.07$ & $0.60 \pm 0.04$ \\
GMC                       & $0.83 \pm 0.01$ & $0.78 \pm 0.05$ & $0.47 \pm 0.04$ & $0.36 \pm 0.08$ & $0.34 \pm 0.08$ & $0.29 \pm 0.07$ & $0.58 \pm 0.05$ & $0.51 \pm 0.00$ & $0.59 \pm 0.05$ & $0.47 \pm 0.02$ \\
CORAL                     & $0.93 \pm 0.01$ & $0.93 \pm 0.01$ & $0.00 \pm 0.00$ & $0.00 \pm 0.00$ & $0.00 \pm 0.00$ & $0.00 \pm 0.00$ & $0.00 \pm 0.00$ & $0.00 \pm 0.00$ & $0.00 \pm 0.00$ & $0.00 \pm 0.00$ \\
AMDF                      & $0.92 \pm 0.02$ & $0.94 \pm 0.01$ & $0.00 \pm 0.00$ & $0.00 \pm 0.00$ & $0.00 \pm 0.00$ & $0.00 \pm 0.00$ & $0.00 \pm 0.00$ & $0.00 \pm 0.00$ & $0.00 \pm 0.00$ & $0.00 \pm 0.00$ \\
REACH (naive fusion)      & $0.93 \pm 0.01$ & $0.94 \pm 0.01$ & $0.88 \pm 0.04$ & $0.86 \pm 0.00$ & $0.88 \pm 0.03$ & $0.90 \pm 0.03$ & $0.92 \pm 0.02$ & $0.88 \pm 0.01$ & $0.76 \pm 0.01$ & $0.83 \pm 0.02$ \\
REACH                     & $0.93 \pm 0.00$ & $0.95 \pm 0.01$ & $0.85 \pm 0.07$ & $0.88 \pm 0.00$ & $0.87 \pm 0.00$ & $0.88 \pm 0.04$ & $0.90 \pm 0.02$ & $0.94 \pm 0.01$ & $0.77 \pm 0.02$ & $0.86 \pm 0.03$ \\
\hline
\hline
\textbf{CUBE DOUBLE} & BC & IQL & BC & IQL & BC & IQL & BC & IQL & BC & IQL\\
\hline
E2E - All            & $0.55 \pm 0.05$ & $0.74 \pm 0.02$ & $0.00 \pm 0.00$ & $0.00 \pm 0.00$ & $0.00 \pm 0.00$ & $0.00 \pm 0.00$ & $0.00 \pm 0.00$ & $0.00 \pm 0.00$ & $0.00 \pm 0.00$ & $0.00 \pm 0.00$ \\
\hline
MetricMM                  & $0.04 \pm 0.02$ & $0.04 \pm 0.02$ & $0.00 \pm 0.00$ & $0.00 \pm 0.00$ & $0.00 \pm 0.00$ & $0.00 \pm 0.00$ & $0.01 \pm 0.00$ & $0.01 \pm 0.01$ & $0.00 \pm 0.00$ & $0.01 \pm 0.01$ \\
MetricMM+BC               & $0.30 \pm 0.04$ & $0.39 \pm 0.05$ & $0.00 \pm 0.00$ & $0.00 \pm 0.00$ & $0.01 \pm 0.00$ & $0.02 \pm 0.01$ & $0.05 \pm 0.01$ & $0.13 \pm 0.04$ & $0.06 \pm 0.00$ & $0.08 \pm 0.00$ \\
GMC                       & $0.50 \pm 0.01$ & $0.48 \pm 0.02$ & $0.06 \pm 0.02$ & $0.05 \pm 0.01$ & $0.02 \pm 0.02$ & $0.04 \pm 0.01$ & $0.17 \pm 0.01$ & $0.16 \pm 0.03$ & $0.10 \pm 0.02$ & $0.10 \pm 0.04$ \\
CORAL                     & $0.23 \pm 0.03$ & $0.19 \pm 0.04$ & $0.00 \pm 0.00$ & $0.00 \pm 0.00$ & $0.00 \pm 0.00$ & $0.00 \pm 0.00$ & $0.00 \pm 0.00$ & $0.00 \pm 0.00$ & $0.00 \pm 0.00$ & $0.00 \pm 0.00$ \\
AMDF                      & $0.28 \pm 0.04$ & $0.29 \pm 0.01$ & $0.00 \pm 0.00$ & $0.00 \pm 0.00$ & $0.00 \pm 0.00$ & $0.00 \pm 0.00$ & $0.00 \pm 0.00$ & $0.00 \pm 0.00$ & $0.00 \pm 0.00$ & $0.00 \pm 0.00$ \\
REACH (naive fusion)      & $0.61 \pm 0.09$ & $0.80 \pm 0.04$ & $0.27 \pm 0.03$ & $0.58 \pm 0.02$ & $0.39 \pm 0.05$ & $0.57 \pm 0.04$ & $0.43 \pm 0.02$ & $0.72 \pm 0.02$ & $0.27 \pm 0.02$ & $0.56 \pm 0.01$ \\
REACH                     & $0.56 \pm 0.02$ & $0.89 \pm 0.04$ & $0.31 \pm 0.04$ & $0.63 \pm 0.03$ & $0.35 \pm 0.02$ & $0.60 \pm 0.04$ & $0.39 \pm 0.03$ & $0.70 \pm 0.02$ & $0.32 \pm 0.02$ & $0.60 \pm 0.04$ \\
\hline
\hline
\textbf{SCENE} & BC & IQL & BC & IQL & BC & IQL & BC & IQL & BC & IQL\\
\hline
E2E - All            & $0.82 \pm 0.03$ & $0.84 \pm 0.04$ & $0.00 \pm 0.00$ & $0.00 \pm 0.00$ & $0.00 \pm 0.00$ & $0.00 \pm 0.00$ & $0.00 \pm 0.00$ & $0.00 \pm 0.00$ & $0.00 \pm 0.00$ & $0.00 \pm 0.00$ \\
\hline
MetricMM                  & $0.17 \pm 0.02$ & $0.11 \pm 0.03$ & $0.00 \pm 0.00$ & $0.00 \pm 0.00$ & $0.01 \pm 0.00$ & $0.01 \pm 0.00$ & $0.04 \pm 0.01$ & $0.01 \pm 0.00$ & $0.03 \pm 0.01$ & $0.01 \pm 0.00$ \\
MetricMM+BC               & $0.60 \pm 0.03$ & $0.61 \pm 0.02$ & $0.00 \pm 0.00$ & $0.01 \pm 0.00$ & $0.08 \pm 0.03$ & $0.07 \pm 0.01$ & $0.08 \pm 0.02$ & $0.02 \pm 0.02$ & $0.05 \pm 0.02$ & $0.08 \pm 0.01$ \\
GMC                       & $0.65 \pm 0.04$ & $0.63 \pm 0.07$ & $0.04 \pm 0.02$ & $0.09 \pm 0.02$ & $0.04 \pm 0.00$ & $0.08 \pm 0.02$ & $0.29 \pm 0.02$ & $0.39 \pm 0.03$ & $0.05 \pm 0.02$ & $0.03 \pm 0.00$ \\
CORAL                     & $0.57 \pm 0.04$ & $0.61 \pm 0.02$ & $0.00 \pm 0.00$ & $0.00 \pm 0.00$ & $0.00 \pm 0.00$ & $0.00 \pm 0.00$ & $0.00 \pm 0.00$ & $0.00 \pm 0.00$ & $0.00 \pm 0.00$ & $0.00 \pm 0.00$ \\
AMDF                      & $0.74 \pm 0.02$ & $0.40 \pm 0.01$ & $0.00 \pm 0.00$ & $0.00 \pm 0.00$ & $0.00 \pm 0.00$ & $0.00 \pm 0.00$ & $0.00 \pm 0.00$ & $0.00 \pm 0.00$ & $0.00 \pm 0.00$ & $0.00 \pm 0.00$ \\
REACH (naive fusion)      & $0.94 \pm 0.03$ & $0.94 \pm 0.01$ & $0.54 \pm 0.02$ & $0.58 \pm 0.06$ & $0.61 \pm 0.02$ & $0.81 \pm 0.01$ & $0.72 \pm 0.05$ & $0.85 \pm 0.04$ & $0.68 \pm 0.06$ & $0.90 \pm 0.04$ \\
REACH                     & $0.93 \pm 0.02$ & $0.95 \pm 0.01$ & $0.49 \pm 0.03$ & $0.63 \pm 0.04$ & $0.64 \pm 0.08$ & $0.87 \pm 0.03$ & $0.72 \pm 0.02$ & $0.83 \pm 0.02$ & $0.74 \pm 0.03$ & $0.91 \pm 0.04$ \\
\hline

\end{tabular}
\label{tab:main_result_with_std_appendix}
\end{table*}

\subsection{Complete Results} \label{app:complete_results}
This appendix presents the complete results corresponding to the experiments reported in Section~\ref{experiments_and_results} of the main text. The evaluation protocol is identical to that used in the main paper: each method is evaluated over three random seeds, with 100 evaluation episodes per seed. While Table~\ref{tab:main_result} reports only the mean success rate, Table~\ref{tab:main_result_with_std_appendix} additionally includes the standard deviation across the three seeds. The results are discussed in Section~\ref{subsec:performance}.

We also provide detailed corruption robustness results for each environment. In the main text, Figure~\ref{fig:mean_corruption_eval} reports the average success rate across all environments as corruption severity increases, illustrating the overall trend. Here, we present the corresponding per-environment results for Cube Single (Figure~\ref{fig:cube_single_corruption_eval}), Cube Double (Figure~\ref{fig:cube_double_corruption_eval}), and Scene (Figure~\ref{fig:scene_corruption_eval}). Averaging the success rates from these three figures yields the aggregate performance shown in Figure~\ref{fig:mean_corruption_eval}. 

\subsection{Additional Ablations}
\label{sec:appendix_ablations}

We next examine the contribution of the three representation learning objectives and the fusion rule used in REACH. We additionally investigate whether some consistent performance gains can be observed in other baselines solely by the modality-dropout augmentation used during pretraining. For each representation variant, the encoder is pretrained under the corresponding objectives, and then identical downstream BC and IQL policies are trained on the learned representation.

\begin{figure*}[t]
    \centering
    \includegraphics[width=0.85\linewidth]{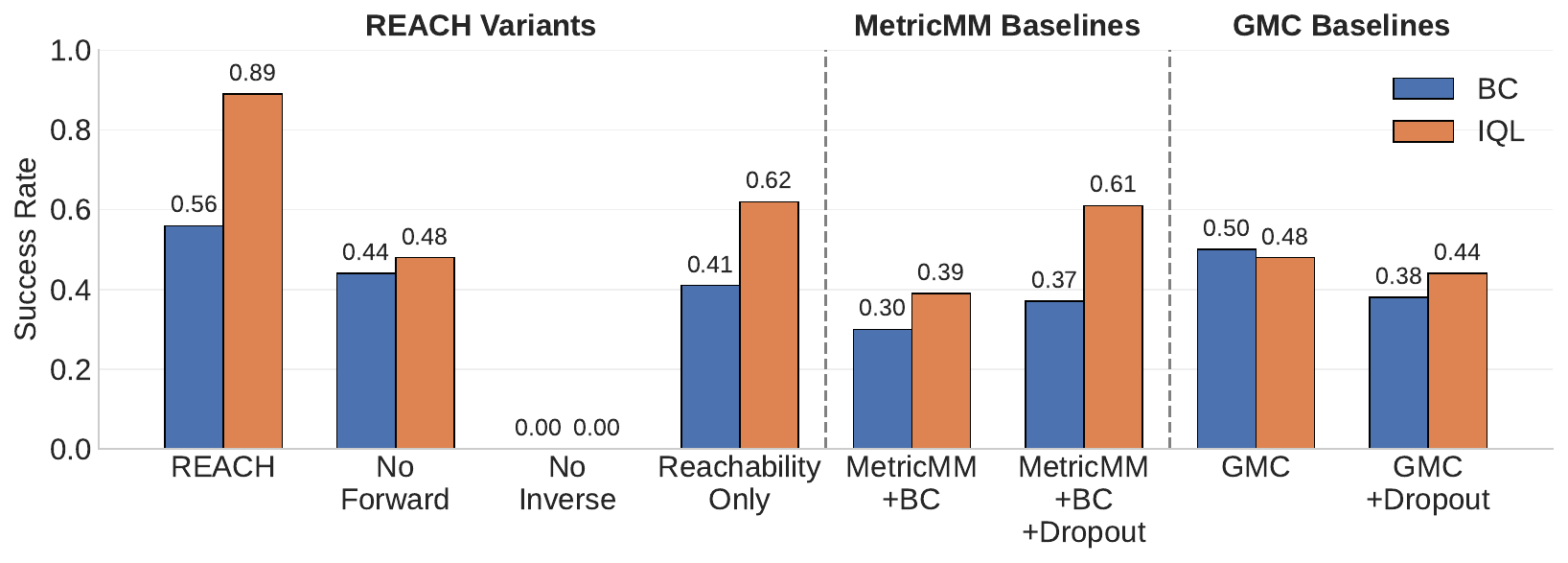}
    \caption{Ablation study of the REACH objectives; all REACH variants use reachability-based trust weights. Success rates of downstream BC and IQL policies using frozen representations pretrained with different objective combinations. Removing inverse dynamics causes performance to collapse, while forward dynamics contributes more modestly. Reachability alone learns useful representations, but the best performance is obtained by jointly optimizing with reachability, forward dynamics, and inverse dynamics losses.}
    \label{fig:ogb_cube_double_ablations}
\end{figure*}

\paragraph{Representation learning objectives.}
Figure~\ref{fig:ogb_cube_double_ablations} summarizes the task success rates obtained under different combinations of representation learning objectives. Removing the inverse dynamics objective causes performance to collapse completely for both BC and IQL, whereas removing only the forward dynamics objective leads to a moderate degradation. This behavior is expected: the forward dynamics objective alone admits degenerate solutions in which the encoder maps all observations to nearly identical latent representations while the dynamics model trivially predicts the same latent at the next timestep. The inverse dynamics objective prevents this collapse by requiring the latent transition $(z_t, z_{t+1})$ to retain sufficient information to recover the demonstrated action, thereby enforcing action-discriminative representations.

Interestingly, reachability supervision remains effective even in the absence of both dynamics objectives. The reachability-only variant achieves success rates of $0.62$ and $0.41$ for IQL and BC, respectively, suggesting that reachability alone provides useful supervision for learning control-relevant representations. Jointly optimizing all three objectives yields the highest success rates among the variants in Figure~\ref{fig:ogb_cube_double_ablations}, suggesting that the objectives capture complementary aspects of the underlying dynamics.

\paragraph{Modality dropout.}
Finally, in Figure~\ref{fig:ogb_cube_double_ablations}, we investigate whether the gains arise simply from the modality-dropout augmentation rather than the proposed reachability objective. To this end, we retrain the strongest baselines, MetricMM+BC and GMC, using the same modality-dropout strategy employed by REACH. Although modality dropout noticeably improves the performance of MetricMM+BC, it remains substantially below REACH. Similar gains are not observed for GMC. This experiment isolates the contribution of the proposed representation-learning objective from that of the augmentation strategy, demonstrating that the improvements cannot be attributed to modality dropout alone.

\begin{figure*}[h] 
    \centering
    \begin{subfigure}[b]{0.29\textwidth}
        \centering
        \includegraphics[width=\textwidth]{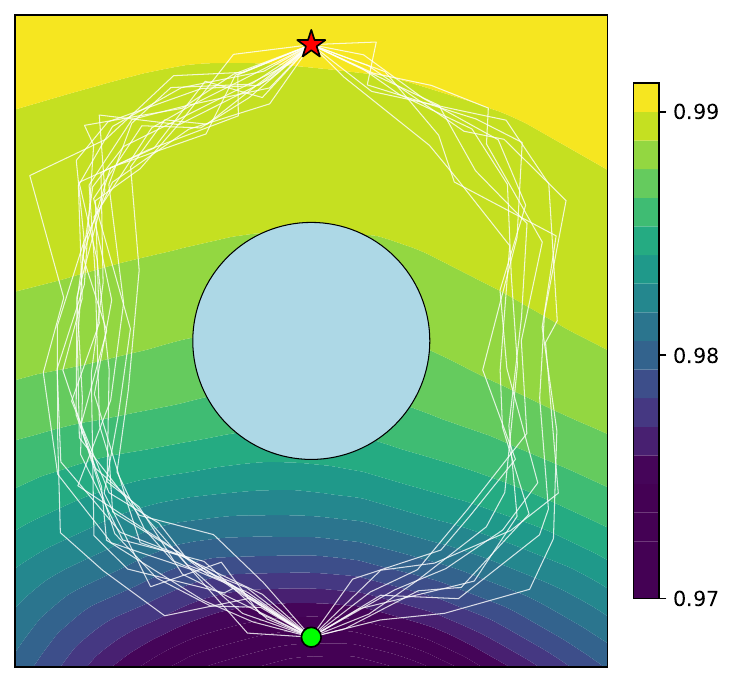}
        \caption{Offline demonstration trajectories and learned reachability contours.}
        \label{fig:rewexp_panel_a}
    \end{subfigure}
    \hfill
    \begin{subfigure}[b]{0.29\textwidth}
        \centering
        \includegraphics[width=\textwidth]{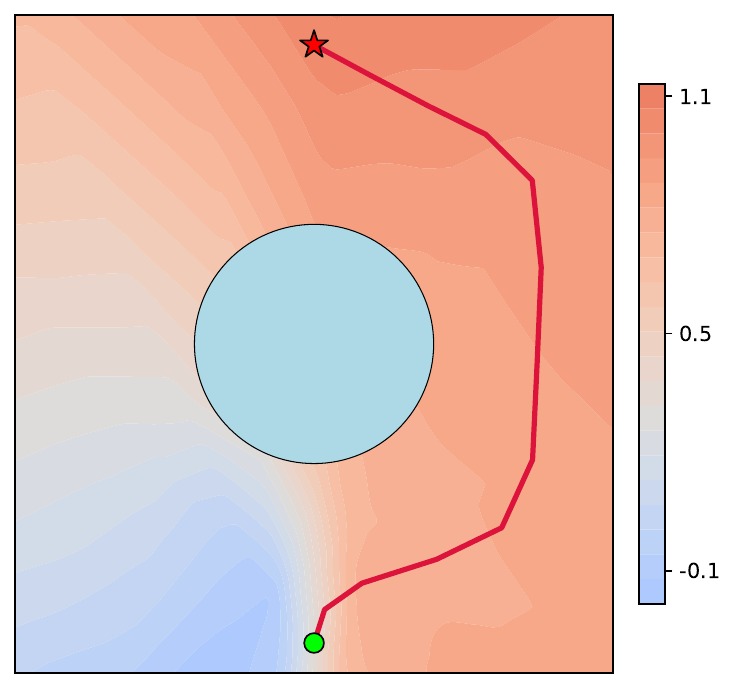}
        \caption{Value function and policy rollout (right-preferred reward).}
        \label{fig:rewexp_panel_b}
    \end{subfigure}
    \hfill 
    \begin{subfigure}[b]{0.29\textwidth}
        \centering
        \includegraphics[width=\textwidth]{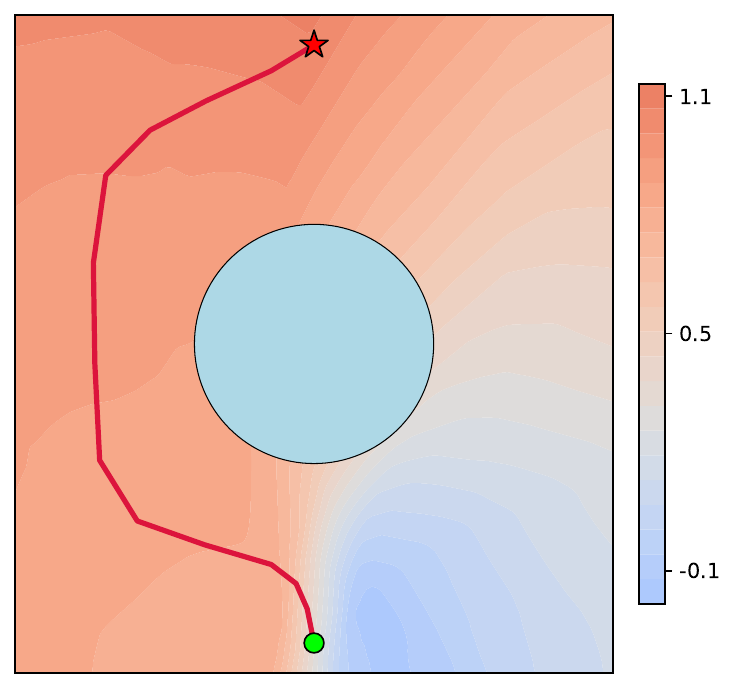}
        \caption{Value function and policy rollout (left-preferred reward).}
        \label{fig:rewexp_panel_c}
    \end{subfigure}
    
    \caption{Reward relabeling experiment. The point robot starts at the green circle and aims to reach the red star while avoiding the circular obstacle (blue). (a) Offline demonstrations used to train REACH, overlaid on the learned reachability contours. The dataset contains trajectories passing on both sides of the obstacle. (b--c) Downstream value functions and policy rollouts obtained after relabeling the same offline dataset with different rewards while keeping the learned representation frozen. In (b), rewards favor the right route; in (c), they favor the left route, illustrating that the same representation supports multiple downstream objectives through reward relabeling alone.}
    \label{fig:rewexp_panels}
\end{figure*}

\FloatBarrier
\subsection{Reward Relabeling Experiment} \label{sec:reward_relabeling_experiment}

A key property of REACH, as also discussed in section \ref{sec:downstream_policy_learning} is that it decouples representation learning from downstream reward optimization. Since the encoder is trained solely from forward dynamics, inverse action consistency, and reachability, the learned latent space should remain reusable across multiple reward functions without retraining, as long as the behavior is represented in the dataset. We evaluate this property using a controlled navigation task.

We first collect an offline dataset of demonstration trajectories for a point robot navigating around a circular obstacle (Fig.~\ref{fig:rewexp_panel_a}). The demonstrations consist of trajectories passing on both the left and right sides of the obstacle. REACH is trained once on the resulting $(x,y)$ observations using the representation objectives described in Section~\ref{subsec:encoder_objectives}, after which the encoder is frozen.

To evaluate representation reuse, we consider two downstream tasks obtained by relabeling the same offline dataset with different reward functions. In the first task, trajectories passing to the left of the obstacle receive a penalty, encouraging the policy to navigate on the right. In the second task, the reward is reversed, penalizing right-side trajectories and favoring the left route. For each reward specification, only the value functions (and the downstream policy) are retrained; the learned representation remains fixed.

Figures ~\ref{fig:rewexp_panel_b} and \ref{fig:rewexp_panel_c} show the resulting value functions and rollout trajectories. Despite being trained from the same frozen REACH representation, the downstream policies successfully adapt to both reward functions, selecting opposite routes around the obstacle while avoiding penalized regions. These results demonstrate that REACH learns task-agnostic latent representations that can support multiple downstream objectives without requiring representation relearning, provided the desired behaviors lie within the support of the offline dataset.

\subsection{The zero-step convention in REACH fusion}
\label{app:zero_step_reachability}
REACH defines reachability through the first hitting time $\tau(g)=\inf\{k\geq 0:z_k=g\}$. A trajectory starting at its goal therefore has $V^\beta(z,z)=1$. This convention also provides a training signal across modalities. When the current fused latent $\bar z_t$ is sampled as the goal, each modality-specific estimate $V_\psi(z_t^\ell,\bar z_t)$ receives a target of one. The known correspondence comes from observing the same timestep across sensors, even when their encoded vectors differ.

\paragraph{Comparison with strictly positive hitting times.}
An alternative is to begin counting after the first transition. Let $\tau^+(g)=\inf\{k\geq 1:z_k=g\}$ and define $U^\beta(z,g)=\mathbb{E}_\beta[\gamma^{\tau^+(g)-1}\mid z_0=z]$,
where a trajectory that never reaches $g$ contributes zero. An observed transition directly into $g$ then receives a target of one.
For $z\neq g$, the two hitting times coincide, so for $0<\gamma<1$, $U^\beta(z,g)=\gamma^{-1}V^\beta(z,g)$.
At the exact fixed points, this common factor cancels in the normalized fusion rule whenever all candidates differ from the previous fused state and their total weight is positive. On the diagonal, however, $U^\beta(z,z)$ measures discounted \emph{return} to $z$. It can be zero if the trajectory leaves $z$ and never returns. The two conventions thus give different supervision at precisely the point where the current measurement agrees with the previous state.

\paragraph{Small motions, sensor lag, and noise.}
A sensor embedding may resemble the previous state (a) when the robot moves only slightly, (b) when a slower sensor repeats its last frame, or (c) when noise makes a fresh observation resemble an earlier one. If the robot has moved little, such a reading may still be informative. The zero-step convention gives the estimator a unit target for observations of the same state, whereas strictly positive hitting times can assign zero self-reachability when the dynamics preclude a return. For a reading that only resembles the previous state, the assigned trust depends on how the estimator generalizes. As the robot moves on, a repeated frame can receive progressively less weight. This is consistent with our empirical observation that $V_\psi(z_0,z_{-1})$ can be close to zero even for consecutive frames. The logged transition provides evidence only for motion from $z_{-1}$ to $z_0$. A high score in the reverse direction would require evidence in the logged data that the behavior can reach $z_{-1}$ again from $z_0$.

\paragraph{Persistent sensor freezing.}
The zero-step anchor raises a practical question: how long does a sensor retain its influence after it stops updating? Our hallucination test substitutes observations from another episode at random steps. Here, a frozen sensor repeats its last valid frame for the remainder of the episode. On Cube Double with IQL, REACH achieves success rates of $0.89$ without corruption and $0.81$, $0.68$, and $0.25$ with one, two, and three frozen sensors, respectively. The frozen sensor initially receives a normalized weight of approximately $0.20$, consistent with its frame still being valid at the onset of freezing. Its weight falls to $0.11$ after two steps and $0.02$ after five, eventually approaching zero. This pattern is consistent with directional reachability: as the robot moves on, the repeated frame represents a progressively earlier state. In this experiment, REACH retains much of its clean performance with one or two frozen sensors, while three frozen sensors substantially reduce success.

\FloatBarrier
\subsection{Limitations}
While the empirical and theoretical results are encouraging, several limitations remain. REACH assumes that the offline dataset provides sufficient coverage of the deployment trajectory manifold; under severe distribution shift, the reliability of both the reachability estimates and the learned forward and inverse dynamics models may degrade. Our empirical evaluation focuses on vision-based modalities, which are prevalent in contemporary robot learning, but does not directly assess heterogeneous sensing modalities such as tactile, force-torque, or proprioceptive inputs. Although the proposed framework is agnostic to the underlying observation modality, validating its effectiveness across broader sensor suites remains an important direction for future work. Extending REACH to online policy improvement and active sensor selection represents an additional promising avenue for future research.

\section{Related Works}
\label{app:related_work}

This section reviews related work from two complementary perspectives: representation learning and multimodal sensor fusion, corresponding to the two principal components of REACH.

\subsection{Representation Learning}
\label{app:rw_representation}

Existing representation learning methods in robotics differ primarily in the structure they encourage the latent space to encode. Reconstruction-based latent dynamics models~\citep{watter2015embed} jointly learn observation reconstruction and latent transitions, requiring the representation to preserve sufficient information for reconstruction. In high-dimensional multimodal settings, this objective may encourage encoding visually salient details that are not directly relevant for downstream decision making. Contrastive and augmentation-based methods~\citep{laskin2020curl,kostrikov2020image} instead learn invariances to observation-preserving transformations, substantially improving sample efficiency from pixels, but do not explicitly encode temporal directionality or long-horizon dynamic consistency.

Bisimulation-based representations~\citep{zhang2020learning} are the closest in spirit to REACH, as both shape the latent space using dynamics-aware objectives. However, bisimulation is defined through reward-aware behavioral equivalence, so changing the downstream reward generally changes the target representation. By contrast, REACH depends only on dynamics and goal-conditioned reachability, allowing a single frozen representation to support multiple downstream reward functions (Section~\ref{sec:reward_relabeling_experiment}). Moreover, bisimulation induces a symmetric pseudometric, whereas reachability is inherently asymmetric: transitions between two states need not be equally likely or equally easy in opposite directions.

REACH's reachability objective belongs to the broader family of goal-conditioned value functions~\citep{schaul2015universal,andrychowicz2017hindsight,eysenbach2022contrastive}. Unlike their conventional use for goal-directed control or policy optimization, REACH uses the learned value function to measure the dynamic consistency of candidate latent representations during sensor fusion. Its asymmetry arises naturally from the Bellman fixed point rather than from an explicitly parameterized quasimetric~\citep{wang2022improved,liu2023metric}. Although conceptually related to control-theoretic notions (and the data-driven extensions) of reachability~\citep{bansal2017hamilton, ganai2023iterative}, REACH learns reachability directly from offline trajectories and does not intend on providing the formal guarantees associated with Hamilton--Jacobi reachability analysis.

Taken together, these approaches specify what information a latent representation should preserve. REACH complements this line of work by additionally addressing how multiple modality-specific latent representations should be combined at deployment when sensor reliability is unknown.

\subsection{Multimodal Sensor Fusion}
\label{app:rw_fusion}

Multimodal fusion methods differ primarily in the signal used to determine each modality's contribution to the fused representation. Classical Bayesian filtering derives fusion weights from an explicit observation-noise model~\citep{thrun2002probabilistic}, which is optimal under its modeling assumptions but requires a probabilistic observation model relating raw measurements to the state. Such models are generally unavailable when dealing with high-dimensional observations that are first mapped into learned latent representations.

Recent learning-based methods replace analytical weighting rules with neural networks. AMDF ~\citep{liu2023alpha}, for example, formulates multimodal fusion as an attention-based Bayesian filter whose learned uncertainty estimates replace an explicit Kalman gain. Similarly, attention-based architectures for large-scale robot policies~\citep{brohan2022rt,zitkovich2023rt,jaegle2021perceiver} learn input-dependent fusion weights jointly with the downstream task. However, because these weighting mechanisms are learned from nominal training data, their behavior under previously unseen sensor corruptions depends on how well the learned attention generalizes beyond the training distribution. A complementary line of work focuses on learning modality-invariant representations prior to fusion. Contrastive objectives~\citep{poklukar2022geometric, becker2023combining, reichlin2026geometry} explicitly align latent representations across modalities, after which fusion is typically performed by simple (or sometimes weighted) averaging. Other work studies the optimization dynamics of multimodal learning, showing that one modality may dominate optimization through gradient imbalance~\citep{wang2020makes,wu2022characterizing,pezeshki2021gradient}, and proposes training-time balancing strategies such as gradient modulation~\citep{peng2022balanced}. These approaches improve the quality of the learned representations but do not explicitly estimate the reliability of individual observations at deployment.

Among existing multimodal representation learning methods, MetricMM~\citep{reichlin2026geometry} is most closely related to REACH. MetricMM uses a learned dynamics prediction to define a reference latent, assigning higher weight to observations that lie closer to the predicted state under a Euclidean metric. REACH instead evaluates both the modality-specific latents and the dynamics prediction itself under the same goal-conditioned reachability function. Unlike Euclidean distance, reachability is inherently asymmetric: two latent states may be dynamically close in one direction but not the other. This allows the trust signal to reflect directional consistency with the behavior trajectories represented in the offline dataset rather than geometric proximity alone.

\section{Theoretical Analysis} \label{appendix:proofs}

\paragraph{Proposition~\ref{prop:contraction}.} 
For a fixed latent encoder, the Bellman operator defined in Eq.~(\ref{eq:bellman}) is a $\gamma$-contraction under the supremum norm. Consequently, it admits a unique fixed point $V^*$, and repeated application of the operator converges to $V^*$.

\begin{proof}[Proof of Proposition~\ref{prop:contraction}]
For any bounded functions
\[
U,V:\mathcal{Z}\times\mathcal{Z}\rightarrow[0,1]
\]
and any pair $(z,z')$, we have
\begin{align*}
&\big|(\mathcal{T}U)(z,z')-(\mathcal{T}V)(z,z')\big|
\\
&=
\Big|
\max\!\Big\{
\mathbf{1}_{z=z'},
\gamma\,
\mathbb{E}_{z_1\sim P_\beta(\cdot\mid z)}
U(z_1,z')
\Big\}
\\
&\hspace{2.4cm}-
\max\!\Big\{
\mathbf{1}_{z=z'},
\gamma\,
\mathbb{E}_{z_1\sim P_\beta(\cdot\mid z)}
V(z_1,z')
\Big\}
\Big|
\\
&\le
\Big|
\gamma\,
\mathbb{E}_{z_1\sim P_\beta(\cdot\mid z)}
U(z_1,z')
-
\gamma\,
\mathbb{E}_{z_1\sim P_\beta(\cdot\mid z)}
V(z_1,z')
\Big|
\\
&\le
\gamma\, \mathbb{E}_{z_1\sim P_\beta(\cdot\mid z)}
\big|
U(z_1,z')
-
V(z_1,z')
\big|
\\
&\le \gamma\, \|U-V\|_\infty,
\end{align*}
where the first inequality uses the fact that
\[
|\max\{a,x\}-\max\{a,y\}|
\le
|x-y|,
\]
i.e., $\max\{a,\cdot\}$ is $1$-Lipschitz in its second argument, and the
second inequality follows from Jensen's inequality.

Taking the supremum over $(z,z')$ yields
\[
\|\mathcal{T}U-\mathcal{T}V\|_\infty
\le
\gamma\,
\|U-V\|_\infty,
\]
establishing that $\mathcal{T}$ is a $\gamma$-contraction on
$\left(L^\infty(\mathcal{Z}\times\mathcal{Z}),\|\cdot\|_\infty\right)$.
Since this space is complete and $\gamma<1$, the Banach fixed-point theorem
guarantees the existence of a unique fixed point $V^*$ together with uniform
convergence of the value iteration sequence.
\end{proof}

\paragraph{Proposition~\ref{prop:transfer}.} 
Let $\pi$ be any policy satisfying
\[
D_{\mathrm{KL}}
\bigl(
\pi(\cdot\mid z)
\,\|\, 
\pi_\beta(\cdot\mid z)
\bigr)
\le \epsilon, \qquad \forall\,z\in\mathcal Z,
\]
and let $V^\pi$ and
$V^*:=V^{\pi_\beta}$ denote the fixed points of the
Bellman operators induced by $\pi$ and $\pi_\beta$,
respectively. Then
\[
\|V^\pi-V^*\|_\infty
\le \frac{\gamma}{1-\gamma} \sqrt{\frac{\epsilon}{2}}.
\]

\begin{proof}[Proof of Proposition~\ref{prop:transfer}]
Let $\mathcal T_\pi$ and $\mathcal T_{\pi_\beta}$ denote the
Bellman operators corresponding to policies $\pi$ and $\pi_\beta$,
respectively. By Proposition~\ref{prop:contraction},
both operators are $\gamma$-contractions with fixed points
\[
V^\pi=\mathcal T_\pi V^\pi,
\qquad
V^*=\mathcal T_{\pi_\beta}V^*.
\]

Using the triangle inequality,
\begin{align*}
\|V^\pi-V^*\|_\infty
&=
\|
\mathcal T_\pi V^\pi
-
\mathcal T_{\pi_\beta}V^*
\|_\infty
\\
&\le
\|
\mathcal T_\pi V^\pi
-
\mathcal T_\pi V^*
\|_\infty
+
\|
\mathcal T_\pi V^*
-
\mathcal T_{\pi_\beta}V^*
\|_\infty
\\
&\le
\gamma
\|V^\pi-V^*\|_\infty
+
\|
\mathcal T_\pi V^*
-
\mathcal T_{\pi_\beta}V^*
\|_\infty,
\end{align*}
where the final inequality follows from the contraction property.

It therefore remains to bound the second term.
Fix $(z,z')$ and define
\[
f_z(a)
:=
\mathbb E_{z_1\sim P(\cdot\mid z,a)}
\bigl[
V^*(z_1,z')
\bigr].
\]
Since $V^*:\mathcal Z\times\mathcal Z\rightarrow[0,1]$,
we have $f_z(a)\in[0,1]$ for every action $a$.
Hence,
\begin{align*}
&
\big|
(\mathcal T_\pi V^*)(z,z')
-
(\mathcal T_{\pi_\beta}V^*)(z,z')
\big|
\\
&\le
\gamma
\Big|
\mathbb E_{a\sim\pi(\cdot\mid z)}
f_z(a)
-
\mathbb E_{a\sim\pi_\beta(\cdot\mid z)}
f_z(a)
\Big|
\\
&\le
\gamma\,
\mathrm{TV}
\bigl(
\pi(\cdot\mid z),
\pi_\beta(\cdot\mid z)
\bigr)
\\
&\le
\gamma
\sqrt{
\frac12
D_{\mathrm{KL}}
\bigl(
\pi(\cdot\mid z)
\,\|\,
\pi_\beta(\cdot\mid z)
\bigr)
}
\\
&\le
\gamma
\sqrt{\frac{\epsilon}{2}},
\end{align*}
where the first inequality uses the $1$-Lipschitz property of
$\max\{a,\cdot\}$,
the second uses the standard bound
\[
|\mathbb E_Pf-\mathbb E_Qf|
\le
(b-a)\,
\mathrm{TV}(P,Q),
\qquad
f\in[a,b],
\]
and the third follows from Pinsker's inequality.

Taking the supremum over $(z,z')$ yields
\[
\|
\mathcal T_\pi V^*
-
\mathcal T_{\pi_\beta}V^*
\|_\infty
\le
\gamma
\sqrt{\frac{\epsilon}{2}}.
\]

Substituting this bound into the previous inequality gives
\[
\|V^\pi-V^*\|_\infty \le
\gamma \|V^\pi-V^*\|_\infty
+
\gamma \sqrt{\frac{\epsilon}{2}},
\]
and rearranging completes the proof:
\[
\|V^\pi-V^*\|_\infty
\le \frac{\gamma}{1-\gamma} \sqrt{\frac{\epsilon}{2}}.
\]
\end{proof}

\paragraph{Proposition~\ref{prop:consistency}.} 
Let $\{z_{t}^{\ell}\}_{\ell=1}^{N}$ denote the modality-specific latent representations at time $t$, partitioned into clean modalities $\mathcal C$ and corrupted modalities $\mathcal X$, with $|\mathcal C|=N_c$ and $|\mathcal X|=N_x$. Suppose the reachability function separates clean and corrupted observations in the sense that
\[
V^*(z_{t-1},z_{t}^{\ell})
\ge
V_{\mathrm{clean}},
\qquad
\ell\in\mathcal C,
\]
\[
V^*(z_{t-1},z_{t}^{\ell})
\le
V_{\mathrm{corrupt}},
\qquad
\ell\in\mathcal X,
\]
where $0\le V_{\mathrm{corrupt}} < V_{\mathrm{clean}}$.
Let $z_t^*$ denote the trust-weighted fusion of all modalities,
\[
z_t^* = \sum_{\ell=1}^{N} w_\ell z_{t}^{\ell},
\qquad
w_\ell
=
\frac{V^*(z_{t-1},z_{t}^{\ell})}
{\sum_{j=1}^{N}V^*(z_{t-1},z_{t}^{j})},
\]
and let $z_c^*$ denote the corresponding fusion restricted to clean modalities only. Then
\[
\|z_t^*-z_c^*\|
\le
\kappa
\max_{\ell\in\mathcal X,\;j\in\mathcal C}
\|z_{t}^{\ell}-z_{t}^{j}\|,
\]
where the contamination factor $\kappa$ is
\[
\kappa
=
\frac{N_xV_{\mathrm{corrupt}}}
{N_cV_{\mathrm{clean}}
+
N_xV_{\mathrm{corrupt}}} \quad .
\]

\begin{proof}[Proof of Proposition~\ref{prop:consistency}]
Write
\[
V_\ell:=V^*(z_{t-1},z_{t}^{\ell}),
\]
and define
\[
S_c:=\sum_{\ell\in\mathcal C}V_\ell,
\qquad
S_x:=\sum_{\ell\in\mathcal X}V_\ell,
\qquad
S:=S_c+S_x.
\]
When $S_x=0$, there are no corrupted modalities and the result is immediate.
Hence assume $S_x>0$, and define the trust-weighted fusion over corrupted
modalities,
\[
z_x^*
=
\frac1{S_x}
\sum_{\ell\in\mathcal X}
V_\ell\,z_{t}^{\ell}.
\]
The full fusion decomposes as
\[
z_t^*
=
\frac1S
\sum_{\ell=1}^{N}
V_\ell z_{t}^{\ell}
=
\frac{S_c}{S}z_c^*
+
\frac{S_x}{S}z_x^*,
\]
which immediately gives
\begin{equation}
\label{eq:decomp}
z_t^*-z_c^*
=
\frac{S_x}{S}
\left(
z_x^*-z_c^*
\right).
\end{equation}
We first bound the contamination weight.
By assumption,
\[
S_c
\ge
N_cV_{\mathrm{clean}},
\qquad
S_x
\le
N_xV_{\mathrm{corrupt}}.
\]
Since the function
\[
x\mapsto\frac{x}{c+x}
\]
is increasing for every fixed $c>0$,
\[
\frac{S_x}{S}
=
\frac{S_x}{S_c+S_x}
\le
\frac{S_x}
{N_cV_{\mathrm{clean}}+S_x}
\le
\frac{N_xV_{\mathrm{corrupt}}}
{N_cV_{\mathrm{clean}}
+
N_xV_{\mathrm{corrupt}}}
=
\kappa.
\]
Next, we bound the displacement
$\|z_x^*-z_c^*\|$.
Since both $z_x^*$ and $z_c^*$ are convex combinations of latent vectors,
there exist coefficients
$\{\alpha_\ell\}_{\ell\in\mathcal X}$ and
$\{\beta_j\}_{j\in\mathcal C}$
satisfying
\[
\alpha_\ell,\beta_j\ge0,
\qquad
\sum_{\ell\in\mathcal X}\alpha_\ell=1,
\qquad
\sum_{j\in\mathcal C}\beta_j=1,
\]
such that
\[
z_x^*
=
\sum_{\ell\in\mathcal X}
\alpha_\ell z_{t}^{\ell},
\qquad
z_c^*
=
\sum_{j\in\mathcal C}
\beta_j z_{t}^{j}.
\]
Therefore,
\[
z_x^*-z_c^*
=
\sum_{\ell\in\mathcal X}
\sum_{j\in\mathcal C}
\alpha_\ell\beta_j
\left(
z_{t}^{\ell}-z_{t}^{j}
\right),
\]
and by the triangle inequality,
\[
\|z_x^*-z_c^*\|
\le
\sum_{\ell\in\mathcal X}
\sum_{j\in\mathcal C}
\alpha_\ell\beta_j
\|z_{t}^{\ell}-z_{t}^{j}\|
\le
\max_{\ell\in\mathcal X,\;j\in\mathcal C}
\|z_{t}^{\ell}-z_{t}^{j}\|.
\]

Combining this bound with~\eqref{eq:decomp} yields
\[
\|z_t^*-z_c^*\| \le
\kappa
\max_{\ell\in\mathcal X,\;j\in\mathcal C}
\|z_{t}^{\ell}-z_{t}^{j}\|,
\]
which completes the proof.
\end{proof}

\end{document}